%% file: main.tex
\documentclass[11pt]{article}

\usepackage[preprint]{acl}
\usepackage{times}

\usepackage{latexsym}
\input{math_commands.tex}

\usepackage[T1]{fontenc}
\usepackage[utf8]{inputenc}
\usepackage{amsmath,amsfonts}
\usepackage{array}
\usepackage{booktabs}
\usepackage{graphicx}
\usepackage{textcomp}
\usepackage{microtype}
\usepackage{url}
\usepackage{placeins}
\usepackage{float}

\newcolumntype{P}[1]{>{\raggedright\arraybackslash}p{#1}}

\newcommand{\methodfull}{Stable Factor Alignment (SFA)}
\newcommand{\hist}{h}
\newcommand{\obs}{y_{\mathrm{obs}}}
\newcommand{\cand}{y}

\begin{document}

\title{Surface Similarity Alone Is Insufficient for Simulation Fidelity: Stable Factor Alignment for Mental Health User Simulation}

\input{authors}

\maketitle

\begingroup
\renewcommand{\thefootnote}{\fnsymbol{footnote}}
\setcounter{footnote}{2}
\footnotetext{Corresponding author.}
\endgroup

\begin{abstract}
Mental-health user simulation requires plausible responses that reflect the dialogue history, yet counseling datasets typically provide only one observed continuation. Treating this continuation as the unique target can favor incidental wording over alternative expressions of compatible affective and behavioral states. We propose \methodfull, which discovers recurring response factors through exploratory factor analysis and screens them for cross-validated predictability from profiles and dialogue histories. The retained factors define a weighted space for ranking candidate responses against the observation and constructing preferences for iterative direct preference optimization. Blind same-history comparisons indicate that surface-divergent, factor-close responses can remain relatively plausible. On a Chinese counseling corpus, SFA improves stable-factor alignment relative to the untuned backbone. In multi-turn interactions, SFA achieves the highest mean LLM-judged responsiveness and non-repetition among the evaluated systems. Text-similarity and specificity-continuity rankings favor other systems, while SFA's general-capability benchmark scores remain close to the backbone. These results support history-predictable response structure as an alignment target for one-to-many mental-health user simulation.
\end{abstract}

\section{Introduction}
Mental-health dialogue systems use user simulators for training, offline evaluation, and safety testing before involving real help-seekers. Beyond fluency, simulated clients should express profile- and history-consistent emotion, engagement, disclosure, and interpersonal stance. Language offers measurable affective and relational signals that support response analysis \citep{tausczik2010liwc,mergenthaler1996emotion}. Psychotherapy research connects aspects of these interactional processes to therapeutic outcomes \citep{horvath1991alliance,flueckiger2018alliance,amrhein2003commitment}.

Counseling corpora usually provide only one observed next response per history, although several continuations may be plausible. Supervised fine-tuning (SFT) on single-reference targets can favor incidental wording over alternative expressions of compatible affective and behavioral states. Reference-based text metrics capture lexical or semantic similarity \citep{lin2004rouge,zhang2020bertscore}, but do not fully capture response state or verify factual correctness. Generated alternatives should preserve facts established in the profile and dialogue while allowing differences in expression.

Diversity-promoting and latent-variable dialogue models address the multiplicity of possible replies \citep{li2016diversity,zhao2017diversity}. Mental-health simulators ground responses in profiles, cognitive conceptualizations, or state control \citep{wang2024patient,qiu2026interactive,yang2025consistent}. Eeyore also uses supervised and expert-informed preference learning for depression-profile adherence \citep{liu2025eeyore}. We ask which recurring response dimensions can be predicted from observational dialogue histories and used to construct preferences.

Recurring behavioral structure can coexist with substantial within-person variation \citep{mischel1995caps,shoda1994intraindividual,fleeson2001density}. Recurrence alone is insufficient for alignment: a dimension may recur across a corpus without being predictable from the available profile and history. Historical predictability therefore provides a criterion for selecting which response dimensions to constrain. Here, stable factors denote response dimensions selected by cross-validated historical predictability; their values can change with the dialogue.

We propose \methodfull{}, which uses historical predictability to select preference dimensions. Exploratory factor analysis (EFA) identifies recurring dimensions in embedded observed responses, and cross-validated prediction screens them for historical predictability. The retained factors form a weighted space for ranking generated candidates against the observed response and constructing preferences for iterative direct preference optimization (DPO) \citep{rafailov2023dpo}. These preferences target selected response regularities while permitting other expressive variation.

The contributions of this work are:
\begin{itemize}
\item We assess the relative plausibility of surface-divergent alternatives through blind same-history judging by a large language model (LLM).
\item We derive DPO preferences from recurring response factors selected and weighted by cross-validated historical predictability.
\item We characterize tradeoffs between stable-factor alignment and text similarity, and assess multi-turn behavior, general capability, and selective factor-space diversity.
\end{itemize}

\section{Related Work}
\subsection{Affective Computing in Mental Health Dialogue}
Affective computing encompasses emotional and relational processes beyond categorical emotion \citep{picard1997affective,calvo2010affect}. Counseling-language studies measure process signals in observed interactions \citep{althoff2016counseling,sharma2020empathy}; psychotherapy research likewise links alliance and client language to outcomes \citep{flueckiger2018alliance,amrhein2003commitment}. These studies motivate measuring simulated client stance. Our focus is learning such response structure from corpora with one observed continuation per history.

\subsection{User Simulation for Interactive Dialogue Systems}
Task-oriented user simulators represent user goals through semantic dialogue acts or generated natural-language responses \citep{schatzmann2007agenda,kreyssig2018neural}. Mental-health simulators must also represent evolving affect and behavior. PATIENT-$\psi$ uses cognitive conceptualizations \citep{wang2024patient}, Interactive Agents uses personalized client roles \citep{qiu2026interactive}, and Consistent Client Simulation controls state transitions and actions \citep{yang2025consistent}. Eeyore instead fine-tunes depression-profile clients with supervised and preference learning \citep{liu2025eeyore}. These methods ground responses in specified profiles, states, or expert preferences; SFA learns its preference dimensions from recurring, history-predictable response variation.

Evaluations of simulated and human clients find that matching topics need not imply matching expression or attitudes \citep{hoang2026standardised}. TherapyGym assesses therapeutic fidelity and safety \citep{huang2026therapygym}; PSI-Bench evaluates patient simulators at turn, dialogue, and population levels \citep{hoang2026psibench}. Our evaluation covers single-response alignment, text similarity, and multi-turn behavior.

\subsection{One-to-Many Dialogue Generation and Single-Reference Supervision}
Diversity-promoting and latent-variable dialogue models recognize that one history permits multiple replies \citep{li2016diversity,zhao2017diversity}. Single-reference lexical metrics correlate weakly with open-domain human judgments \citep{liu2016evaluate}, while reference-assisted evaluation retains useful proximity information \citep{shi2023rade}. ROUGE and BERTScore measure surface or semantic overlap \citep{lin2004rouge,zhang2020bertscore}. We use blind within-history comparisons to examine the plausibility of alternatives with different levels of text similarity and factor alignment.

\subsection{Preference Optimization and Task-Specific Preference Signals}
DPO optimizes response pairs without learning a separate reward model \citep{rafailov2023dpo}, leaving the choice of preference signal to the task. Eeyore uses model- and expert-generated preferences for depression-profile adherence \citep{liu2025eeyore}. SFA screens data-derived response factors for historical predictability, then contrasts generated candidates in that restricted space to construct DPO preferences.

\begin{figure*}[!t]
\centering
\includegraphics[width=\textwidth]{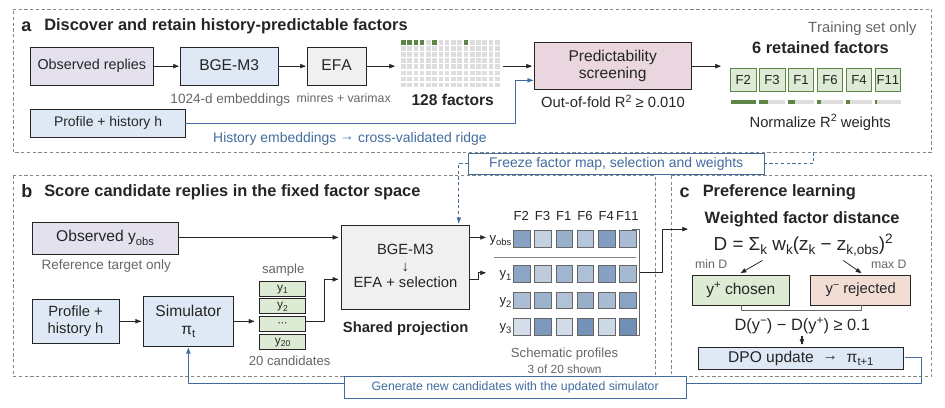}
\caption{Overview of Stable Factor Alignment (SFA). SFA first extracts recurring response factors, then keeps the subset predictable from the simulator input. The retained factors define a weighted target space for candidate scoring, preference construction, and DPO-based simulator training.}
\label{fig:overview}
\end{figure*}

\section{Problem Formulation}
Let $\hist$ be the profile and dialogue history, and let $\obs$ be its observed next user response. This single observation samples a potentially one-to-many distribution:
\begin{equation}
  \obs \sim P(Y \mid \hist),
\end{equation}
SFA seeks responses $\cand$ with $\mathbf{z}_s(\cand)\approx\mathbf{z}_s(\obs)$ on historically predictable factors, using their observed values as the alignment target. We test whether divergent candidates remain plausible (RQ0), whether the factors are predictable (RQ1), whether alignment improves simulator quality (RQ2), and whether general capability is retained (RQ3).

\section{Method}
\subsection{Overview}
Fig.~\ref{fig:overview} shows response-factor discovery and screening, candidate scoring in the fixed factor space, and iterative DPO training.

\subsection{Latent Response Factor Discovery}
We embed observed training responses with BGE-M3 \citep{chen2024m3}, standardize the 1024 retained dimensions, and apply minres EFA with varimax rotation \citep{fabrigar1999efa}. Parallel analysis selects the factor count.

Let $\mathbf{e}_i \in \mathbb{R}^d$ be the response embedding for the $i$-th observed response. EFA maps this embedding to a factor score vector:
\begin{equation}
  \mathbf{z}_i = f_{\mathrm{EFA}}(\mathbf{e}_i) \in \mathbb{R}^{K}.
\end{equation}
The dimensions are learned from response embeddings; descriptive labels are assigned after extraction and serve only to interpret the factors. We next estimate their predictability from the available profile and history.

\subsection{Historical Predictability Estimation}
Let $\mathbf{x}_i$ embed the profile and dialogue history. For each response factor $k$, cross-validated ridge regression predicts $z_{ik}$ from $\mathbf{x}_i$ \citep{hoerl1970ridge}. We measure out-of-fold predictability:
\begin{equation}
  R^2_k = 1 - \frac{\sum_i (z_{ik} - \hat{z}_{ik})^2}{\sum_i (z_{ik} - \bar{z}_k)^2}.
\end{equation}
Only factors with $R^2_k\geq\tau=0.010$ are retained as stable factors. The remaining factors are termed non-stable relative to this criterion.

\subsection{Stable Factor Space}
Let $\mathcal{S}$ be the selected factors and $\mathbf{z}_s(\cand)=[z_k(\cand)]_{k\in\mathcal{S}}$. Each factor receives a normalized predictability weight:
\begin{equation}
  w_k = \frac{\max(R^2_k,0)}{\sum_{j \in \mathcal{S}} \max(R^2_j,0)}.
\end{equation}
The candidate-to-observation distance is:
\begin{equation}
  D(\cand,\obs) = \sum_{k \in \mathcal{S}} w_k \left(z_k(\cand)-z_k(\obs)\right)^2.
  \label{eq:distance}
\end{equation}
This score measures candidate deviation from the observed response in the selected factor coordinates.

\subsection{Stable-Factor Preference Construction and DPO Optimization}
For each history, we sample candidate responses from the current simulator and score them with Eq.~\eqref{eq:distance}. The minimum-distance candidate is $y^+$ and the maximum-distance candidate is $y^-$. A pair is retained only if:
\begin{equation}
  D(y^{-},\obs) - D(y^{+},\obs) \geq m,
\end{equation}
where $m=0.1$. The observed response is not added to the candidate pool. Retained pairs train the simulator with DPO; the updated simulator supplies candidates for the next iteration. Preference is determined by factor distance rather than lexical proximity.

\subsection{Embedding-Based DPO Baseline}
Embedding-DPO (Emb-DPO) uses the same candidate sampling and DPO procedure, but ranks candidates by full-response embedding cosine distance to the observation. It tests global semantic matching against factor-specific alignment.

\section{Experimental Setup}
\subsection{Dataset}
Experiments use fully observational Chinese mental-health dialogue records with a system-level user profile, dialogue history, and observed next help-seeker response. The study does not provide counseling services or introduce an intervention. A conversation-disjoint split provides 4660 training examples from 233 conversations and 1180 held-out examples from 59 conversations (Appendix Table~\ref{tab:data}).

\subsection{Models}
The common backbone is Qwen2.5-7B-Instruct \citep{qwen2024qwen25}. We compare its untuned Base with SFT on observed responses, Emb-DPO ranked by BGE-M3 cosine distance, and SFA ranked by stable-factor distance. Both DPO methods use the same 20-candidate sampling, candidate-only pairs, five one-epoch iterations, and LoRA configuration \citep{hu2021lora}; the observed response is never a chosen candidate. SFT runs for 10 epochs. The main comparison reports SFT after five epochs and both DPO methods after five iterations. Appendix~\ref{app:reproducibility} specifies checkpoints, optimization, decoding, hardware, and conversation-level leakage control.

We also adapt three published client-simulation strategies to the same backbone and assess them on single-response and multi-turn metrics. IA uses personalized client-role prompting \citep{qiu2026interactive}; CCS controls client states and actions \citep{yang2025consistent}; PATIENT-$\psi$ uses profile/history-grounded cognitive conceptualization \citep{wang2024patient}. All three strategies are implemented and evaluated on the common backbone and the present dataset. Appendix~\ref{app:domain_baselines} details the control prompts and evaluation scope of each baseline.

Two SFA ablations, also trained for five iterations, examine the factor-selection threshold and preference weights. The w/o positive-$R^2$ cutoff variant sets $\tau=0$ and retains 12 factors with nonnegative out-of-fold $R^2$. The w/o $R^2$-based weighting variant retains the six selected factors but assigns uniform preference weights.

\subsection{Stable Factor Construction}
Factor discovery, standardization, and screening use only the training split. Parallel analysis at a 95th-percentile random-eigenvalue threshold selects 128 EFA factors; six meet $R^2\geq0.010$ (Appendix Table~\ref{tab:app_parallel} and Table~\ref{tab:factor_selection}). The appendix gives the complete ranking, projection, normalization, and post-hoc interpretation examples; neither those labels nor test responses enter factor selection.

\subsection{Evaluation Metrics}
Held-out single-response generations are scored by weighted stable-factor L2 and factor MAE, alongside text similarity (embedding cosine, character ROUGE-L F1, and Chinese BERTScore F1). All systems, including both ablations, use the same fixed six-factor projection and normalized $R^2$ weights for evaluation. Multi-turn interaction evaluation runs 15 counselor--client rounds on the same 50 fixed held-out cases per simulator; checkpoint-level analysis uses a 30-case subset. Qwen3.6-27B \citep{qwen2026qwen36} serves as both the simulated counselor and the trajectory judge for responsiveness, specificity-continuity, and non-repetition. Character-bigram overlap and adjacent-turn stable-factor L2 are automatic repetition and change-magnitude diagnostics, respectively. Definitions and judging details appear in Appendix~\ref{app:simfid}.

Human calibration involved three clinical counseling practitioners who each held a master's degree in psychology and had at least four years of professional experience. Each scored the same 70 generated 15-round trajectories from ten source conversations and seven systems. They used the same three subjective dimensions and 1--5 scale. Unrounded three-rater means represent human consensus; Spearman correlations with LLM scores measure rank agreement (Appendix~\ref{app:human_evaluation}).

General capability is assessed separately using all 1,319 GSM8K \citep{cobbe2021gsm8k} and 14,042 MMLU \citep{hendrycks2021mmlu} questions; MMLU question-weighted accuracy is primary. Paired question-bootstrap intervals and Holm-corrected McNemar tests compare each checkpoint with Base (Appendix~\ref{app:general_capability}).

Ten-sample generations additionally assess whether within-history variation concentrates in stable or non-stable EFA factors.

\subsection{One-to-Many Relative Plausibility Protocol}
To test the one-to-many premise independently of model ranking, we pool ten generations per held-out history from Base, SFT, Emb-DPO, and SFA at the reported checkpoints. Within each history, candidates are sampled from factor-close/far and character-ROUGE-L surface-close/distant strata; these are sampling categories, not plausibility labels. The four model conditions share the same backbone.

A blind Qwen3.6-27B judge ranks 2--4 randomly relabeled responses per history. It sees the profile and dialogue but not the observation, source model, stratum, or metrics. The rubric rewards context-consistent state and stance, permits supported changes, and penalizes unsupported shifts and mechanical echo. Appendix~\ref{app:one_to_many} specifies filters, quantiles, prompts, and full comparisons.

\section{Results and Discussion}
\subsection{RQ0: Relative Plausibility of Surface-Divergent Alternatives}
The candidate pool contains 45,042 valid responses across 1,180 held-out histories. Factor-close/surface-distant candidates occur in 1,116 histories. The median within-history correlation between stable-factor alignment and character ROUGE-L F1 is 0.170; Appendix Figure~\ref{fig:app_candidate_geometry}(a) shows the candidate geometry and full construction diagnostics.

Blind judging covered 763 candidates from 200 sampled histories; the common-history comparison uses the 164 histories containing all four strata. Factor-close/surface-distant responses ranked above the factor-far/surface-distant negative control in 99/164 histories (60.4\%, 95\% CI: 53.0--67.7\%; Holm-adjusted $p=0.049$ across six contrasts), but were nearly tied with surface-close/factor-far responses (52.4\%; Table~\ref{tab:pairwise_judge} and Appendix Figure~\ref{fig:app_candidate_geometry}(b)). Their four-way Top-2 rate was 54.9\% (Appendix Table~\ref{tab:one_to_many_validity}). The overall stratum effect is small (Kendall's $W=0.049$).

\begin{table}[!t]
\centering
\footnotesize
\setlength{\tabcolsep}{2pt}
\begin{tabular}{@{}P{0.31\columnwidth}ccc@{}}
\toprule
Comparison & Wins & Win rate & Holm $p$\\
\midrule
F+/S- vs. F-/S- & 99/164 & 0.604 & 0.049\\
F+/S- vs. F-/S+ & 86/164 & 0.524 & 0.585\\
F+/S- vs. F+/S+ & 74/164 & 0.451 & 0.483\\
F+/S+ vs. F-/S+ & 92/164 & 0.561 & 0.413\\
F+/S+ vs. F-/S- & 113/164 & 0.689 & $<0.001$\\
F-/S+ vs. F-/S- & 97/164 & 0.591 & 0.093\\
\bottomrule
\end{tabular}
\caption{Blind same-history pairwise comparisons across 164 histories with all four strata. F/S denote factor/surface closeness (+) or distance (-). Two-sided binomial $p$-values are Holm-adjusted across all six contrasts.}
\label{tab:pairwise_judge}
\end{table}

The near-tie between factor-close/surface-distant and surface-close/factor-far alternatives shows the limits of either criterion for predicting the LLM judge's ranking. All four automatic metrics agree with its within-history pairwise ordering 56.5--57.4\% of the time (Appendix Table~\ref{tab:app_metric_assoc}). These comparisons assess relative plausibility across candidate strata, supporting the one-to-many supervision premise. Source-model proportions differ across strata (Appendix~\ref{app:one_to_many}), so this analysis does not provide a trained-model ranking.

\subsection{SFA Preference Construction}
Each of the five SFA iterations yields at least 4641 retained pairs. Mean rejected--chosen factor-distance margins range from 2.242 to 2.699, well above the 0.1 threshold. Appendix~\ref{app:preference} details these construction diagnostics through candidate distributions, pair statistics, and reuse across iterations.

\subsection{RQ1: Historical Predictability of Response Factors}
Factor construction identifies 128 recurring EFA response factors and retains six with out-of-fold $R^2\geq0.010$ as stable factors. Table~\ref{tab:factor_selection} reports their predictability and normalized weights. F2 contributes 50.5\% of the total weight, with $R^2=0.185$ and Pearson $r=0.435$. The other selected factors have smaller positive $R^2$ values; the remaining 122 do not meet the selection criterion. Thus recurrence and historical predictability are distinct properties under the screening procedure.

\begin{table}[!t]
\centering
\small
\setlength{\tabcolsep}{5pt}
\begin{tabular}{@{}lrr@{}}
\toprule
Factor & OOF $R^2$ & Weight\\
\midrule
F2 & 0.1848 & 0.505\\
F3 & 0.0643 & 0.176\\
F1 & 0.0467 & 0.128\\
F6 & 0.0289 & 0.079\\
F4 & 0.0274 & 0.075\\
F11 & 0.0135 & 0.037\\
\midrule
F108 (excluded) & 0.0099 & --\\
\bottomrule
\end{tabular}
\caption{History-predictable factors and normalized $R^2$ weights. The screening threshold is $R^2\geq0.010$; F108 is the highest-ranked excluded factor. The full ranking appears in Appendix Table~\ref{tab:app_factor_boundary}.}
\label{tab:factor_selection}
\end{table}

Appendix Table~\ref{tab:app_factor_examples} illustrates the selected factor orientations with training-response excerpts. The descriptive labels summarize recurring response patterns in those examples.

The modest selected $R^2$ values indicate partial regularity in response factors given the profile and history. Screening directs alignment toward this predictable subset, consistent with situation-conditioned accounts of stable behavior alongside within-person variation \citep{mischel1995caps,shoda1994intraindividual,fleeson2001density}. Diversity-oriented dialogue models address the multiplicity of replies \citep{li2016diversity,zhao2017diversity}; historical predictability supplies a criterion for choosing which response dimensions to constrain.

\subsection{RQ2: Single-Response Alignment and Text Similarity}
Table~\ref{tab:main} compares Base, SFT, Emb-DPO, SFA, three domain client-simulation baselines, and two SFA ablations at the reported checkpoints. SFA obtains the lowest held-out single-response weighted stable-factor distance and factor MAE among all nine systems. Relative to Base, it reduces this distance from 1.080 to 1.013, a 6.214\% relative improvement. SFT does not improve either stable-factor error measure over Base.

\begin{table*}[!t]
\centering
\footnotesize
\setlength{\tabcolsep}{1.7pt}
\renewcommand{\arraystretch}{1.08}
\begin{tabular}{@{}l cc@{\hspace{3.5pt}}ccc@{\hspace{3.5pt}}ccccc@{}}
\toprule
& \multicolumn{2}{c}{Stable-Factor Align.} & \multicolumn{3}{c}{Text Similarity} & \multicolumn{5}{c}{Multi-Turn Interaction Evaluation}\\
\cmidrule(lr){2-3}\cmidrule(lr){4-6}\cmidrule(l){7-11}
Model & W-L2 $\downarrow$ & MAE $\downarrow$ & Cos. $\uparrow$ & R-L $\uparrow$ & BS $\uparrow$ & Resp. $\uparrow$ & Spec. $\uparrow$ & Non-rep. $\uparrow$ & B-Ovl. $\downarrow$ & Adj-L2\\
\midrule
Base & 1.080 & 0.923 & 0.651 & 0.194 & 0.683 & 3.080 & 2.780 & 2.220 & 0.254 & 0.879\\
SFT & 1.099 & 0.951 & 0.634 & \textbf{0.205} & 0.671 & 2.160 & 2.320 & 1.700 & 0.371 & 1.002\\
Emb-DPO & 1.027 & 0.878 & \textbf{0.676} & \underline{0.200} & \textbf{0.692} & 3.080 & 2.900 & 1.940 & 0.250 & 0.848\\
IA~\citep{qiu2026interactive} & 1.077 & 0.919 & 0.648 & 0.198 & 0.682 & \underline{3.160} & 3.000 & 2.140 & 0.231 & 0.878\\
CCS~\citep{yang2025consistent} & 1.090 & 0.946 & 0.636 & 0.174 & 0.674 & 3.140 & 2.960 & \underline{2.480} & 0.229 & 0.887\\
PATIENT-$\psi$~\citep{wang2024patient} & 1.083 & 0.933 & 0.648 & 0.197 & 0.682 & 3.100 & \textbf{3.040} & 2.380 & \underline{0.220} & 0.892\\
\midrule
SFA (full) & \textbf{1.013} & \textbf{0.868} & 0.655 & 0.194 & 0.685 & \textbf{3.320} & \underline{3.020} & \textbf{2.680} & \textbf{0.210} & 0.838\\
\quad w/o positive-$R^2$ cutoff & 1.029 & 0.883 & 0.658 & 0.193 & 0.686 & 3.080 & 2.840 & 2.220 & 0.247 & 0.831\\
\quad w/o $R^2$-based weighting & \underline{1.018} & \underline{0.875} & \underline{0.662} & 0.195 & \underline{0.687} & 2.920 & 2.740 & 2.000 & 0.251 & 0.841\\
\bottomrule
\end{tabular}
\caption{Simulator-quality results at the reported checkpoints (SFT after five epochs; Emb-DPO and SFA after five iterations). Single-response metrics use all 1,180 held-out examples; 15-round interaction metrics use 50 fixed cases. W-L2 and MAE measure stable-factor error; Cos., R-L, and BS denote embedding cosine, character ROUGE-L F1, and Chinese BERTScore F1. Interaction evaluation reports responsiveness (Resp.), specificity-continuity (Spec.), non-repetition (Non-rep.), character-bigram overlap (B-Ovl.), and adjacent-turn stable-factor L2 (Adj-L2). Adj-L2 diagnoses change magnitude and is not ranked for quality. The cutoff ablation retains 12 nonnegative-OOF-$R^2$ factors ($\tau=0$); the weighting ablation retains six factors with uniform weights. Bold/underline mark best/second-best scores in directional columns; ties share marks. Appendix Table~\ref{tab:app_checkpoint_results} gives 30-case checkpoint results.}
\label{tab:main}
\end{table*}

For single-response quality, Emb-DPO achieves the highest embedding cosine and BERTScore F1, while SFT obtains the highest ROUGE-L F1. The three domain baselines have higher W-L2 (1.077--1.090) than SFA, although IA and PATIENT-$\psi$ obtain higher ROUGE-L F1.

Removing the positive-$R^2$ cutoff increases W-L2 from 1.013 to 1.029 and MAE from 0.868 to 0.883. Removing $R^2$-based weighting yields W-L2 of 1.018 and MAE of 0.875. Both variants obtain higher embedding cosine and BERTScore F1 than full SFA.

The same response representation and EFA basis define both SFA's training preferences and its primary stable-factor evaluation. Improvements on weighted L2 and factor MAE should therefore be interpreted as alignment to the selected target space. Multi-turn metrics assess trajectory behavior, with human ratings providing a separate check on the LLM judge.

\subsection{Multi-Turn Interaction Evaluation}
We evaluate each simulator in a 15-round interaction with the same prompt-based simulated counselor. On the 50-case cohort in Table~\ref{tab:main}, SFA obtains the highest mean responsiveness (3.320) and non-repetition (2.680), together with the lowest character-bigram overlap (0.210). PATIENT-$\psi$ has the highest specificity-continuity (3.040), followed by SFA (3.020). Adjacent-turn stable-factor L2 measures change magnitude; lower values can reflect continuity or collapse and require joint interpretation with judge scores and repetition.

The ablations provide descriptive comparisons of the screening and weighting choices. Removing the positive-$R^2$ cutoff lowers responsiveness from 3.320 to 3.080, specificity-continuity from 3.020 to 2.840, and non-repetition from 2.680 to 2.220. Character-bigram overlap increases from 0.210 to 0.247. Uniform weighting yields judge scores of 2.920, 2.740, and 2.000 and overlap of 0.251. Adj-L2 decreases from 0.838 to 0.831 under the cutoff ablation despite its lower judge scores.

The domain comparisons assess SFA alongside client-specific prompting, cognitive conceptualization, and explicit state/action control. Relative to IA, SFA increases non-repetition by 0.540 (paired conversation-cluster bootstrap 95\% confidence interval: 0.220--0.846). Character-bigram overlap decreases by 0.021 (95\% interval: 0.007--0.036); the other three intervals include zero. Relative to CCS, SFA has higher means on all three judge scores and lower overlap, whose reduction of 0.019 has an interval of 0.002--0.038. Relative to PATIENT-$\psi$, non-repetition increases by 0.300 (0.093--0.510), while specificity-continuity is 0.020 lower. Adj-L2 decreases by 0.053 (0.014--0.094); the other three intervals include zero. These 10,000-resample intervals treat the 33 source conversations as clusters and are unadjusted for multiple comparisons. The clearest paired quality advantages concern repetition; smaller adjacent-factor distances describe reduced change magnitude. Single-response text-similarity rankings do not fully determine multi-turn interaction results under adaptive counselor-driven dialogue.

The interaction results characterize client behavior in the shared simulated-counselor setting. Practitioner ratings provide a separate check on these LLM-based scores \citep{arnaout2026responsible}.

\subsection{Human--LLM Judge Agreement}
Across the 70 rated trajectories, LLM scores correlate positively with three-rater mean consensus: Spearman $\rho=0.650$ for responsiveness, $0.516$ for specificity-continuity, and $0.570$ for non-repetition. The correlations provide a rank-based check on the LLM judge for this sample. Appendix Table~\ref{tab:human_judge_agreement} reports the results and Section~\ref{app:human_evaluation} gives conversation-cluster bootstrap intervals.

\subsection{Selective Diversity in Factor Space}
Ten-sample generation measures within-history variation in the two factor groups. Compared with SFT, SFA reduces diversity over stable factors from 0.998 to 0.685, while retaining non-stable diversity of 1.016. Emb-DPO has still lower stable diversity (0.599) but also lower non-stable diversity (0.869). SFA thus shows more selective contraction in the learned factor space than Emb-DPO. Appendix Figure~\ref{fig:selective_diversity} and Section~\ref{app:simfid} provide factor-level distributions, definitions, and checkpoint comparisons.

\subsection{RQ3: General Capability}
\begin{figure}[!t]
\centering
\includegraphics[width=\columnwidth]{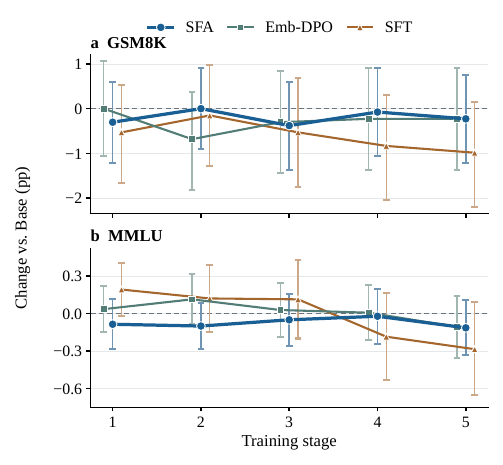}
\caption{General-capability trajectories relative to Base: (a) GSM8K ($n=1{,}319$); (b) question-weighted MMLU ($n=14{,}042$). Intervals for all three methods are paired question-bootstrap 95\% confidence intervals; markers at the same stage are offset horizontally for visibility. Panels use different vertical scales. Stages count SFT epochs or DPO iterations, with different training budgets.}
\label{fig:general_capability}
\end{figure}

Figure~\ref{fig:general_capability} shows general-capability changes across all five stages relative to Base. Base achieves 91.13\% on GSM8K and 70.42\% on question-weighted MMLU. SFA fluctuates around Base without a monotonic decline: GSM8K spans 90.75--91.13\% and MMLU spans 70.31--70.40\%. After the fifth iteration, SFA achieves 90.90\% and 70.31\%, respectively. The paired changes are $-0.23$ percentage points (95\% confidence interval: $-1.21$ to $0.76$) and $-0.11$ points ($-0.33$ to $0.11$). These benchmarks show no detectable large capability loss under SFA, but do not establish equivalence. Appendix Section~\ref{app:general_capability} and Table~\ref{tab:app_general_capability} report exact scores for all checkpoints, inference, and MMLU output-compliance diagnostics.

\subsection{Synthesis and Evaluation Implications}
The RQ0 comparisons show that surface-divergent responses can receive favorable relative rankings, while factor screening identifies a small, partially predictable subset of response dimensions. SFA connects these findings by using observed values in that subset to construct preferences. Its lower stable-factor error and more selective diversity contraction are consistent with this choice of alignment target.

The model rankings differ across text similarity, stable-factor alignment, and multi-turn behavior. Emb-DPO leads embedding cosine and BERTScore, whereas SFA leads stable-factor alignment, responsiveness, and non-repetition at the reported checkpoints. These measures answer different questions about generated responses and are useful in combination. Related mental-health evaluations examine therapeutic behavior and patient trajectories \citep{huang2026therapygym,hoang2026psibench}; population-level audits additionally consider how individual outputs aggregate into simulated populations \citep{keough2026psychbench}.

The ablation point estimates favor full SFA on stable-factor error and multi-turn judge scores within the evaluated DPO procedure. Factor discovery, iterative candidate generation, and DPO remain shared across these variants. Checkpoint choice also affects the comparison: in the 30-case analysis, different SFA iterations lead different multi-turn metrics (Appendix Table~\ref{tab:app_checkpoint_results}). Selecting preference dimensions by historical predictability offers a concrete way to constrain response variation while retaining flexibility elsewhere in the learned factor space.

\section{Conclusion}
Observed user responses are samples from a one-to-many distribution, motivating alignment targets that accommodate alternative continuations. SFA discovers recurring response factors, filters them by historical predictability, and uses factor-based preferences for DPO. It obtains the lowest single-response stable-factor error among the compared systems and favorable multi-turn responsiveness and repetition results. GSM8K and MMLU scores remain close to the backbone. These results support historical predictability as a criterion for choosing preference dimensions in mental-health user simulation.
\label{page:main-text-end}

\section*{Limitations}
SFA connects historical predictability with preference learning and improves stable-factor alignment, responsiveness, and non-repetition in our evaluations. Current evidence covers one Chinese corpus, one backbone family, and one simulated counselor; multilingual, cross-cultural, and multi-seed validation remains needed.

The factor space depends on embedding and EFA choices and the selection threshold; its post-hoc labels are not validated clinical constructs. The observed response remains a single noisy target, and human calibration covers only ten cases and three raters. GSM8K and MMLU assess selected capabilities; high-risk and downstream settings remain untested.

\section*{Acknowledgements}
We used ChatGPT to assist with language polishing and manuscript organization. The authors reviewed the AI-assisted outputs and take full responsibility for the final content.
\label{page:statements-end}

\FloatBarrier
\bibliography{references}

\FloatBarrier
\appendix
\input{appendix}

\end{document}

%% file: math_commands.tex
\usepackage{amsmath,amsfonts,bm}

\def\eqref#1{equation~\ref{#1}}

\def\1{\bm{1}}

\DeclareMathAlphabet{\mathsfit}{\encodingdefault}{\sfdefault}{m}{sl}
\SetMathAlphabet{\mathsfit}{bold}{\encodingdefault}{\sfdefault}{bx}{n}

%% file: authors.tex
\author{
\textbf{Jingkai Lin\textsuperscript{1}, Mingyu Chen\textsuperscript{1}, Xiaofen Xing\textsuperscript{1}} \\
\textbf{Liankai Huang\textsuperscript{1}, Lin Wang\textsuperscript{2}, Xiangmin Xu\textsuperscript{3,\textdagger}} \\
\textsuperscript{1}South China University of Technology, Guangzhou, China \\
\textsuperscript{2}Guangdong University of Foreign Studies, Guangzhou, China \\
\textsuperscript{3}Foshan University, Foshan, China \\
\texttt{\{eelinjingkai, eemingyuchen, eehlk\}@mail.scut.edu.cn}, \\
\texttt{\{xfxing, xmxu\}@scut.edu.cn}, \texttt{wonglinog@gmail.com}
}

\hypersetup{
  pdftitle={Surface Similarity Alone Is Insufficient for Simulation Fidelity: Stable Factor Alignment for Mental Health User Simulation},
  pdfauthor={Jingkai Lin, Mingyu Chen, Xiaofen Xing, Liankai Huang, Lin Wang, Xiangmin Xu},
  pdfsubject={Mental-health user simulation with history-predictable response factors},
  pdfkeywords={user simulation, mental health dialogue, stable factor alignment, preference optimization, dialogue evaluation}
}

%% file: appendix.tex
\raggedbottom
\setcounter{topnumber}{4}
\setcounter{bottomnumber}{3}
\setcounter{totalnumber}{6}
\renewcommand{\topfraction}{0.95}
\renewcommand{\bottomfraction}{0.90}
\renewcommand{\textfraction}{0.05}
\renewcommand{\floatpagefraction}{0.80}
\renewcommand{\dblfloatpagefraction}{0.80}

\section{Reproducibility and Implementation Details}
\label{app:reproducibility}

\subsection{Data Partition and Leakage Control}
The conversation-disjoint split contains 4660 training examples from 233 conversations and 1180 held-out examples from 59 conversations. No conversation appears in both splits. Factor discovery, the response-embedding standardizer, the EFA model, factor-score normalization, historical-predictability screening, and all SFT/DPO updates use only the training split. The held-out split is used for single-response evaluation, the ten-sample diversity analysis, and construction of the one-to-many relative-plausibility pool. The main interaction evaluation uses 50 fixed, randomly selected held-out cases.

The simulator input consists of the system-level client profile followed by the available counselor--client history. The observed next client response is the SFT target and is used to estimate the stable-factor target for preference construction. It is not inserted as a chosen response in either DPO method.

\begin{table}[!bp]
\centering
\small
\begin{tabular}{@{}lrr@{}}
\toprule
Split & Train & Test\\
\midrule
Examples & 4660 & 1180\\
Conversations & 233 & 59\\
Mean history turns & 75.080 & 77.440\\
Median history turns & 64 & 67\\
Mean target chars & 51.240 & 57.960\\
Median target chars & 34 & 36\\
\bottomrule
\end{tabular}
\caption{Dataset statistics for the conversation-disjoint split.}
\label{tab:data}
\end{table}

\subsection{Training Configuration}
\begin{table*}[!t]
\centering
\footnotesize
\setlength{\tabcolsep}{3.2pt}
\renewcommand{\arraystretch}{1.08}
\begin{tabular}{@{}P{0.16\textwidth}P{0.25\textwidth}P{0.25\textwidth}P{0.25\textwidth}@{}}
\toprule
Setting & SFT & Emb-DPO & SFA\\
\midrule
Base model & \multicolumn{3}{c}{Qwen2.5-7B-Instruct}\\
Adapter & \multicolumn{3}{c}{LoRA on all linear layers; rank 8; alpha 32; dropout 0.05; no bias}\\
Training data & 4660 observed next-response targets & Candidate-only preference pairs & Candidate-only preference pairs\\
Training schedule & 10 epochs & Five iterations; one DPO epoch per iteration & Five iterations; one DPO epoch per iteration\\
Learning rate & $10^{-5}$ & $10^{-4}\times0.8^{t-1}$ at iteration $t$ & $10^{-4}\times0.8^{t-1}$ at iteration $t$\\
DPO setting & Not applicable & $\beta=0.1$; one pair per prompt & $\beta=0.1$; one pair per prompt\\
Preference score & Not applicable & Cosine distance in the full response-embedding space & Weighted squared distance over the six selected factors\\
Batching & \multicolumn{3}{c}{Four processes; per-device batch 1; gradient accumulation 8; effective batch 32}\\
Maximum sequence length & \multicolumn{3}{c}{32768 tokens}\\
Reported checkpoint & Epoch 5 & Iteration 5 & Iteration 5\\
Hardware & \multicolumn{3}{c}{Four NVIDIA A800 GPUs}\\
\bottomrule
\end{tabular}
\caption{Training and candidate-generation configuration.}
\label{tab:app_training}
\end{table*}

Table~\ref{tab:app_training} consolidates the settings shared across the adapted models. The two DPO methods use the same candidate-generation and optimization machinery; they differ in the space used to rank candidates. Emb-DPO uses cosine distance between normalized BGE-M3 embeddings, whereas SFA uses the weighted squared stable-factor distance defined in Appendix~\ref{app:factors}.

For each DPO prompt, vLLM samples 20 responses with at most 1024 new tokens, temperature 0.8, top-$p$ 0.9, and repetition penalty 1.05. Duplicate generations can reduce the number of distinct candidates. The closest candidate is chosen, the farthest is rejected, and the pair is retained only when the score margin is at least 0.1. Appendix~\ref{app:preference} reports candidate availability, pair margins, and reuse across iterations.

Training uses ms-swift on four NVIDIA A800 GPUs. All adapted models have maximum sequence length 32768, and SFT uses warmup ratio 0.03. Each DPO iteration uses one epoch and $\beta=0.1$. The DPO learning-rate schedule has a floor of $5\times10^{-8}$; its iteration-5 rate is $4.096\times10^{-5}$. Candidate generation uses vLLM with tensor parallel size 4, bfloat16 weights, and maximum model length 32768.

\section{Stable-Factor Construction Diagnostics}
\label{app:factors}

\subsection{Factor-Number Selection}
All 1024 response-embedding dimensions passed the low-variance filter. They were standardized using training-set statistics before minres EFA with varimax rotation. Parallel analysis retained a factor when its empirical eigenvalue exceeded the 95th percentile from the random-data reference. The boundary values in Table~\ref{tab:app_parallel} show that rank 128 is the last retained component; rank 129 falls below the random 95th-percentile eigenvalue. The less conservative Kaiser rule would retain 184 components, but it is not used by SFA.

\begin{table}[!tbp]
\centering
\small
\setlength{\tabcolsep}{4.0pt}
\begin{tabular}{@{}rrrr@{}}
\toprule
Rank & Actual & Random 95th & Retain\\
\midrule
124 & 1.710 & 1.646 & Yes\\
125 & 1.683 & 1.643 & Yes\\
126 & 1.662 & 1.641 & Yes\\
127 & 1.650 & 1.638 & Yes\\
128 & 1.645 & 1.635 & Yes\\
129 & 1.624 & 1.632 & No\\
130 & 1.607 & 1.630 & No\\
131 & 1.592 & 1.627 & No\\
\bottomrule
\end{tabular}
\caption{Parallel-analysis boundary.}
\label{tab:app_parallel}
\end{table}

\subsection{Historical-Predictability Boundary}
Table~\ref{tab:app_factor_boundary} reports the twelve factors with the highest out-of-fold $R^2$, including normalized weights for the six retained factors. Twelve have positive $R^2$, but only six reach $\tau=0.010$. The next factor, F108, falls just below the boundary at 0.0099. Across all 128 factors, the median $R^2$ is $-0.0247$, the 75th percentile is $-0.0112$, and the 95th percentile is 0.0096. Historical-predictability screening therefore selects a small subset of the recurring response dimensions for alignment.

\begin{table}[!tbp]
\centering
\small
\setlength{\tabcolsep}{3.7pt}
\begin{tabular}{@{}lrrrc@{}}
\toprule
Factor & $r$ & OOF $R^2$ & Weight & Selected\\
\midrule
F2   & 0.435 & 0.1848 & 0.505 & Yes\\
F3   & 0.273 & 0.0643 & 0.176 & Yes\\
F1   & 0.241 & 0.0467 & 0.128 & Yes\\
F6   & 0.215 & 0.0289 & 0.079 & Yes\\
F4   & 0.211 & 0.0274 & 0.075 & Yes\\
F11  & 0.182 & 0.0135 & 0.037 & Yes\\
\midrule
F108 & 0.173 & 0.0099 & -- & No\\
F33  & 0.175 & 0.0091 & -- & No\\
F10  & 0.173 & 0.0074 & -- & No\\
F12  & 0.173 & 0.0072 & -- & No\\
F104 & 0.151 & 0.0017 & -- & No\\
F16  & 0.159 & 0.0009 & -- & No\\
\bottomrule
\end{tabular}
\caption{Top factors by historical predictability. Weights normalize the selected factors' out-of-fold $R^2$ values; dashes indicate excluded factors.}
\label{tab:app_factor_boundary}
\end{table}

\subsection{Projection, Normalization, and Distance}
For a new response, SFA applies the training-time embedding-dimension mask and standardizer, projects the standardized embedding with the fitted EFA model, selects factors F2, F3, F1, F6, F4, and F11, and z-normalizes each selected score using its training-set factor-score mean and standard deviation. The normalized predictability weights are 0.505, 0.176, 0.128, 0.079, 0.075, and 0.037 in the same order.

Two related distances appear in the paper. Preference construction uses the weighted squared distance
\begin{equation}
D_{\mathrm{sq}}(y,y_{\mathrm{obs}})=\sum_{k\in\mathcal{S}}w_k
\left[z_k(y)-z_k(y_{\mathrm{obs}})\right]^2,
\label{eq:supp_distance}
\end{equation}
which is the preference score denoted by $D$ in the main paper. Evaluation columns labeled W-L2 use
\begin{equation}
d_{\mathrm{W\mbox{-}L2}}(y,y_{\mathrm{obs}})=\sqrt{D_{\mathrm{sq}}(y,y_{\mathrm{obs}})}.
\end{equation}
The square root preserves pair ordering, while preference margins and evaluation distances use different scales. Preference margins are applied to $D_{\mathrm{sq}}$; W-L2 reports distances on the square-root scale.

All systems share this six-factor evaluation space and its normalized $R^2$ weights. The two ablations alter training preferences, while their evaluation uses the original factors and weights.

\subsection{Representative Examples}
\begin{table*}[p]
\centering
\scriptsize
\setlength{\tabcolsep}{2.7pt}
\renewcommand{\arraystretch}{1.0}
\begin{tabular}{@{}P{0.055\textwidth}P{0.12\textwidth}P{0.246\textwidth}P{0.246\textwidth}P{0.246\textwidth}@{}}
\toprule
Factor & Label & High & Middle & Low\\
\midrule
F2 & Event\slash interpersonal focus
&
\textbf{1.} There was a school knowledge contest and an innovation-practice contest; I did not enter provincial or national events.\par\smallskip
\textbf{2.} I chose education partly from interest, but mainly because teaching offers better benefits and holidays than other jobs.\par\smallskip
\textbf{3.} I was admitted on my third attempt and expected graduate life to be more purposeful than my undergraduate years.
&
\textbf{1.} After entering college, I kept cycling through relationships and changed partners three or four times.\par\smallskip
\textbf{2.} My family mainly farms. My father does manual work, while my mother grows produce in a greenhouse.\par\smallskip
\textbf{3.} I often replay things afterward, feel that I did not handle them well, and remain embarrassed after refusing someone.
&
\textbf{1.} She said she had wanted me to comfort her promptly; if I caused her anger, however, it might be hard for her to say so.\par\smallskip
\textbf{2.} When this happens, I tell him I am angry and stop talking until he comforts me.\par\smallskip
\textbf{3.} I do not want my family to worry, so I usually do not tell them.\\
\midrule
F3 & Internal\slash external processing
&
\textbf{1.} I often reflect on my behavior and feelings, and rationalize actions that seemed reasonable or unreasonable at the time.\par\smallskip
\textbf{2.} I thought I could digest it myself, but over time that stopped working and I kept thinking about it.\par\smallskip
\textbf{3.} I want to know how to heal myself better.
&
\textbf{1.} I want to talk about where my thoughts come from.\par\smallskip
\textbf{2.} I have no particular job in mind and can accept my family's advice; after two years, I am less interested in working in my major.\par\smallskip
\textbf{3.} I used to be obedient and had few leisure activities. Now I want to learn many things, such as swimming and going out.
&
\textbf{1.} Teacher, your summary is very good.\par\smallskip
\textbf{2.} The discipline rating is A.\par\smallskip
\textbf{3.} At my school.\\
\midrule
F1 & Involvement level
&
\textbf{1.} My anxiety is that I spend too little time studying and too much time playing, sleeping, or resting.\par\smallskip
\textbf{2.} My father was domineering. I used to feel nervous around boys and still become tense with teachers or other authority figures.\par\smallskip
\textbf{3.} I considered school counseling, but worried about the counselors' professionalism and privacy protection after hearing one discuss another student's case.
&
\textbf{1.} The last twenty minutes felt okay; I did not expect that I could express so much.\par\smallskip
\textbf{2.} My state is okay; I am relatively engaged and positive.\par\smallskip
\textbf{3.} I want to express my thoughts accurately to others, but I am still far from that goal.
&
\textbf{1.} Yes.\par\smallskip
\textbf{2.} Yes, that is so.\par\smallskip
\textbf{3.} Yes, exactly.\\
\midrule
F6 & Concrete\slash global perspective
&
\textbf{1.} She would not withdraw money because of the bank fee. I offered to cover it, but she still refused and said she never lends money.\par\smallskip
\textbf{2.} In an excellent-member selection, the class monitor submitted a list that included me and several dormmates.\par\smallskip
\textbf{3.} He said everyone else in the dorm felt warm; since I alone felt cold, I should add another blanket myself.
&
\textbf{1.} Sometimes, but experiences of being hit were rare.\par\smallskip
\textbf{2.} It feels as though I was looking for a relative balance point and have now found one.\par\smallskip
\textbf{3.} Yes, this counts as accumulated experience, although it was a lesson from failure.
&
\textbf{1.} Oral English is about 70 percent of overall ability.\par\smallskip
\textbf{2.} After the first consultation, will later sessions become exchanges in which you provide the information you know?\par\smallskip
\textbf{3.} Yes, those are basically the main directions.\\
\midrule
F4 & Attitude valence
&
\textbf{1.} I do perform badly in some areas.\par\smallskip
\textbf{2.} I do not think I am good enough.\par\smallskip
\textbf{3.} Especially in mathematics, I feel that I am really incapable.
&
\textbf{1.} Because I took this job, I also took on more responsibility.\par\smallskip
\textbf{2.} We have been together for more than a year, since last May.\par\smallskip
\textbf{3.} I did not really react. Their game is team-based, so they may see influencing one another as normal.
&
\textbf{1.} This time I actively made friends. I met someone interesting, and shared interests gradually made it easier for us to become friends.\par\smallskip
\textbf{2.} Mainly three close friends; we have known each other since middle school, and our relationship is very good.\par\smallskip
\textbf{3.} Trust means sharing my daily life and seeking support when unhappy. I have one friend to whom I can tell everything.\\
\midrule
F11 & Subjective\slash objective reference
&
\textbf{1.} I used to think I had done something wrong, but I was only treating boys and girls as friends.\par\smallskip
\textbf{2.} Sometimes they think I am targeting them, but I have never done that.\par\smallskip
\textbf{3.} I often lack confidence and think I may not do well.
&
\textbf{1.} I am worried that I will remain trapped in this emotion.\par\smallskip
\textbf{2.} I am not sure; my family wants me to find a job soon and help with household expenses.\par\smallskip
\textbf{3.} I imagine an ordinary happy life: going to work, then returning to dinner and talking with my family.
&
\textbf{1.} After my father died, some money was left with me because my mother does not use online payments well and my younger brother sometimes needs tuition.\par\smallskip
\textbf{2.} I do not need a high salary, but it should at least cover basic living.\par\smallskip
\textbf{3.} An information-technology competition requires teamwork; at least 11 members must develop a project by identifying a problem and analyzing solutions.\\
\bottomrule
\end{tabular}
\caption{Representative response excerpts across stable-factor levels. High and low denote opposite directions in the learned factor coordinate. Examples are translated from Chinese and shortened for readability.}
\label{tab:app_factor_examples}
\end{table*}

After factor construction, we inspected training responses at both ends of each selected factor and responses with scores near zero. Within each level, we selected three clear excerpts consistent with the descriptive axis. The labels summarize the orientations illustrated by these examples and serve only to interpret the learned coordinates.

Middle denotes responses with factor scores close to zero, between the high and low levels. The excerpts are faithful English translations shortened from the original Chinese responses; details not needed to illustrate the local response pattern were omitted.

\section{Preference Construction and Optimization Diagnostics}
\label{app:preference}

\subsection{Construction Procedure}
At iteration $t$, SFA constructs preferences and updates the simulator through the following steps:
\begin{enumerate}
\item Sample up to 20 candidate client responses from the current simulator for each training history.
\item Remove duplicate or unusable candidates and project every retained response into the normalized stable-factor space.
\item Compute $D_{\mathrm{sq}}$ to the observed response, select the minimum-distance candidate as $y^+$, and select the maximum-distance candidate as $y^-$. The observed response itself is not inserted into the pool.
\item Retain at most one pair per history if the rejected--chosen difference in $D_{\mathrm{sq}}$ is at least 0.1.
\item Train one DPO epoch and use the updated adapter to generate the next iteration's candidate pool.
\end{enumerate}

Table~\ref{tab:app_pair_pool} combines candidate availability with mean and median pair distances. Every iteration covers approximately 4.65k histories and produces 82k--92k distinct candidates. Chosen distances remain far below rejected distances and margins. Iteration 5 has more skipped histories because duplicate removal leaves fewer usable candidate sets, but 4641 pairs remain.

\begin{table}[!tbp]
\centering
\footnotesize
\setlength{\tabcolsep}{2.1pt}
\begin{tabular}{@{}lrrrrr@{}}
\toprule
Diagnostic & I1 & I2 & I3 & I4 & I5\\
\midrule
Histories & 4657 & 4658 & 4657 & 4657 & 4646\\
Candidates & 89368 & 92344 & 87289 & 91569 & 82051\\
Pairs & 4657 & 4658 & 4657 & 4656 & 4641\\
Skipped & 3 & 2 & 3 & 4 & 19\\
Chosen median & 0.253 & 0.266 & 0.224 & 0.251 & 0.234\\
Chosen mean & 0.388 & 0.439 & 0.343 & 0.401 & 0.350\\
Rejected mean & 3.078 & 2.811 & 3.042 & 2.643 & 2.767\\
Margin median & 2.292 & 1.998 & 2.311 & 1.893 & 2.105\\
Margin mean & 2.690 & 2.372 & 2.699 & 2.242 & 2.417\\
\bottomrule
\end{tabular}
\caption{Iteration-level candidate-pool and preference-pair diagnostics. Distances and margins use $D_{\mathrm{sq}}$. Candidate counts include only distinct usable responses.}
\label{tab:app_pair_pool}
\end{table}

\begin{figure*}[!t]
\centering
\includegraphics[width=0.93\textwidth]{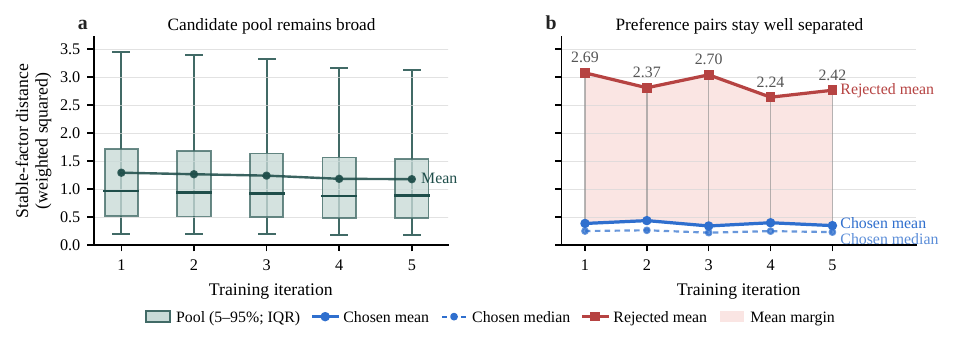}
\caption{SFA candidate distances and preference-pair separation across five iterations. Panel (a) shows all candidates with IQR boxes, 5th--95th percentile whiskers, medians, and means. Panel (b) shows chosen and rejected distances and their mean margins.}
\label{fig:dpo_distance_overview}
\end{figure*}

Figure~\ref{fig:dpo_distance_overview} shows the candidate-distance distributions and chosen--rejected separation across the same five iterations, characterizing the pairs produced by the construction rule.

\subsection{Candidate Reuse Across Iterations}
Table~\ref{tab:app_candidate_overlap} compares exact normalized response strings for histories available in both iterations. Mean set Jaccard never exceeds 0.029, and exact top-1 reuse never exceeds 0.042. The highest overlap occurs between iterations 3 and 5; even there, fewer than one third of common histories contain any exact candidate overlap. Most candidate strings thus differ across iterations in the shared histories.

\section{One-to-Many Relative Plausibility Protocol and Supplementary Results}
\label{app:one_to_many}

\subsection{Within-History Strata}
For history $h$, let $Q_h^p(X)$ be the empirical $p$-quantile of metric $X$ over the pooled candidates from Base, SFT-E5, Emb-DPO-I5, and SFA-I5. Let $D$ be weighted stable-factor L2 and $R$ be character ROUGE-L F1. The four sampling strata are
\begin{align}
\mathrm{F{+}} &: D\leq Q_h^{0.25}(D), &
\mathrm{F{-}} &: D\geq Q_h^{0.75}(D),\\
\mathrm{S{-}} &: R\leq Q_h^{0.40}(R), &
\mathrm{S{+}} &: R\geq Q_h^{0.75}(R).
\end{align}

\begin{table}[!t]
\centering
\small
\setlength{\tabcolsep}{3.0pt}
\begin{tabular}{@{}lrrrr@{}}
\toprule
Pair & Common & Jaccard & Any overlap & Same top-1\\
\midrule
1--2 & 4656 & 0.004 & 0.049 & 0.011\\
1--3 & 4655 & 0.020 & 0.223 & 0.034\\
1--4 & 4656 & 0.006 & 0.062 & 0.011\\
1--5 & 4644 & 0.018 & 0.210 & 0.029\\
2--3 & 4656 & 0.005 & 0.056 & 0.011\\
2--4 & 4656 & 0.003 & 0.038 & 0.006\\
2--5 & 4645 & 0.005 & 0.053 & 0.010\\
3--4 & 4655 & 0.007 & 0.077 & 0.012\\
3--5 & 4644 & 0.029 & 0.308 & 0.042\\
4--5 & 4644 & 0.009 & 0.083 & 0.012\\
\bottomrule
\end{tabular}
\caption{Exact candidate reuse across iterations.}
\label{tab:app_candidate_overlap}
\end{table}

The asymmetric surface threshold provides enough surface-distant candidates while retaining a stricter surface-close positive control. Empty responses, responses outside 4--600 Chinese characters, and rows without valid factor or embedding metrics are removed. Exact de-duplication within each history and stratum lowercases text and removes whitespace, but does not otherwise rewrite the response.

One representative is selected from each available stratum by minimizing distance to the corresponding percentile corner. If $p_D$ and $p_R$ denote within-history percentile ranks, the selection scores are $p_D+p_R$ for F+/S-, $p_D+(1-p_R)$ for F+/S+, $(1-p_D)+(1-p_R)$ for F-/S+, and $(1-p_D)+p_R$ for F-/S-. These operations define sampling strata only; they do not assign plausibility labels.

Table~\ref{tab:app_candidate_construction} reports the full-pool construction diagnostics. The F+/S- stratum covers 94.6\% of histories, and all four strata are available for 947 of 1180 histories. Across histories, the median Spearman correlation between stable-factor alignment (negative weighted L2) and character ROUGE-L is 0.170 (history-bootstrap 95\% confidence interval: 0.154--0.188); for embedding cosine it is 0.324 (0.298--0.341).

\begin{table}[!tbp]
\centering
\small
\setlength{\tabcolsep}{1.6pt}
\begin{tabular}{@{}lrrrrr@{}}
\toprule
Stratum & Hist. & Cov. (\%) & Cand. & Med. W-L2 & Med. R-L\\
\midrule
F+ / S+ & 1135 & 96.2 & 3934 & 0.617 & 0.244\\
F+ / S- & 1116 & 94.6 & 3789 & 0.653 & 0.152\\
F- / S+ & 1020 & 86.4 & 2485 & 1.359 & 0.236\\
F- / S- & 1172 & 99.3 & 5631 & 1.384 & 0.139\\
\bottomrule
\end{tabular}
\caption{Candidate-stratum construction diagnostics. Coverage uses all 1,180 held-out histories. Strata are assigned by within-history quantiles and are not plausibility labels.}
\label{tab:app_candidate_construction}
\end{table}

\begin{figure*}[!t]
\centering
\includegraphics[width=\textwidth]{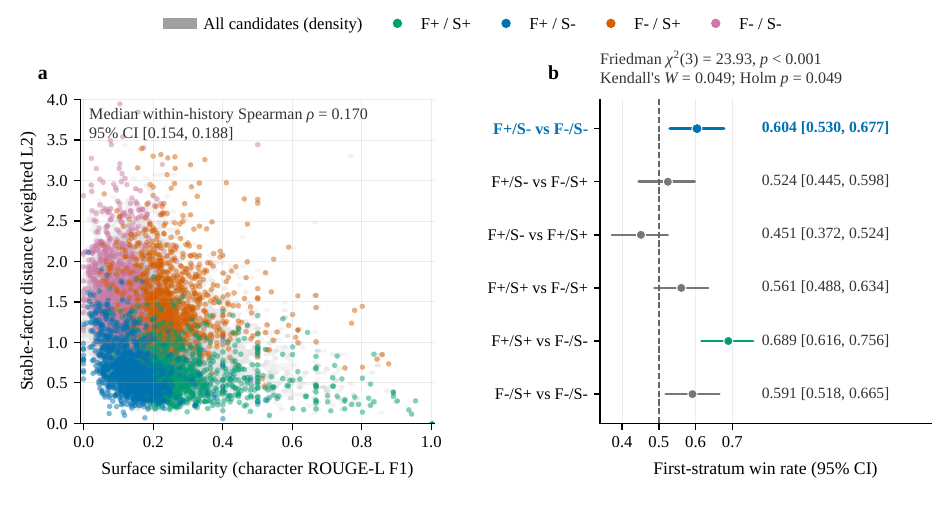}
\caption{One-to-many candidate geometry and relative plausibility. (a) Candidate geometry across 45,042 valid responses and 1,180 held-out histories. Colored points are the 4,443 stratum representatives. The displayed weighted L2 axis stops at 4; the 47 candidates above this limit remain in all analyses. (b) Blind pairwise comparisons across 164 histories with all four strata. Points show first-stratum win rates; whiskers are history-bootstrap 95\% CIs, and the dashed line marks 0.5. The F+S- versus F-S- contrast survives Holm correction across six tests ($p=0.049$); exact values appear in Table~\ref{tab:pairwise_judge}. F/S denote factor/surface closeness (+) or distance (-); strata are sampling categories, not plausibility labels.}
\label{fig:app_candidate_geometry}
\end{figure*}

\subsection{Blind Relative Judge}
The relative judge receives one profile/history and 2--4 randomly relabeled candidates from that history. It does not receive the observed response, source model, stratum, factor metrics, or text-similarity metrics. For each candidate, it judges profile consistency, responsiveness to the latest counselor turn, affective-behavioral plausibility, client-role fidelity, and naturalness. The rubric asks whether the implied state and stance reasonably continue the visible history. Changes in emotion, attitude, willingness, or interpersonal stance remain plausible when supported by the context, whereas abrupt unsupported shifts are downgraded. Lexical echo is not sufficient evidence of plausibility: mechanical repetition and superficial minimal replies are penalized, but meaningful brief responses are not penalized for brevity alone. The reported outcome is a forced best-to-worst ranking without ties.

The judge is Qwen3.6-27B. Decoding uses temperature 0, thinking mode disabled, and at most 1600 output tokens. Candidate order is randomly shuffled.

\subsection{Same-History Pairwise Results}
Table~\ref{tab:one_to_many_validity} and all pairwise comparisons use the same 164 judged histories containing all four strata. Each included history has four candidates, so mean ranks and Top-$k$ rates use a common comparison set. A Friedman test finds an overall stratum effect ($\chi^2(3)=23.93$, $p=2.59\times10^{-5}$), with a small Kendall's $W$ of 0.049.

\begin{table}[!tbp]
\centering
\small
\setlength{\tabcolsep}{3.0pt}
\renewcommand{\arraystretch}{1.02}
\begin{tabular}{@{}lrrr@{}}
\toprule
Stratum & Mean rank $\downarrow$ & Top-1 $\uparrow$ & Top-2 $\uparrow$\\
\midrule
F+ / S+ & 2.201 & 31.7 & 61.0\\
F+ / S- & 2.421 & 27.4 & 54.9\\
F- / S+ & 2.494 & 24.4 & 48.2\\
F- / S- & 2.884 & 16.5 & 36.0\\
\bottomrule
\end{tabular}
\caption{Blind relative ranking on the common-history subset. Top-1 and Top-2 are percentages; all rows use the same 164 forced four-way rankings. Top-$k$ is the fraction ranked among the best $k$ of four candidates. F+/- denote factor-close/far; S+/- denote surface-close/distant.}
\label{tab:one_to_many_validity}
\end{table}

Same-history comparisons in Table~\ref{tab:pairwise_judge} show that F+/S- is ranked above the F-/S- negative control in 99 of 164 histories. This primary comparison remains significant after Holm correction over all six pairwise contrasts. Against F-/S+, F+/S- is ranked higher in 86 histories, giving a near-even split and indicating that surface and factor criteria provide complementary but incomplete signals.

\subsection{Within-History Metric Diagnostics and Candidate Sources}
Table~\ref{tab:app_metric_assoc} measures how often each automatic metric orders a pair of candidates in the same direction as the judge within the same history. Concordance ranges from 0.565 to 0.574 across the four metrics, indicating modest agreement with the judge and similar point estimates.

\begin{table}[!tbp]
\centering
\scriptsize
\setlength{\tabcolsep}{3.0pt}
\begin{tabular}{@{}lrrr@{}}
\toprule
Metric & Pairs & Concord. & 95\% CI\\
\midrule
Weighted L2 & 1090 & 0.574 & [0.538, 0.610]\\
Character ROUGE-L & 1085 & 0.565 & [0.528, 0.599]\\
Character ROUGE-1 & 1085 & 0.568 & [0.531, 0.605]\\
Embedding cosine & 1090 & 0.569 & [0.533, 0.605]\\
\bottomrule
\end{tabular}
\caption{Within-history metric--judge pairwise concordance. Pairs compare candidates from the same history; five tied ROUGE pairs are excluded. Confidence intervals bootstrap complete histories rather than candidate pairs.}
\label{tab:app_metric_assoc}
\end{table}

The stratified sample is not balanced by source model and therefore cannot be used as a model leaderboard. The judged candidates comprise 189 Base, 274 SFT-E5, 148 Emb-DPO-I5, and 152 SFA-I5 responses. The F+/S- stratum spans all four model conditions: 43 Base, 63 SFT-E5, 40 Emb-DPO-I5, and 54 SFA-I5 responses. All four conditions use Qwen2.5-7B-Instruct.

\section{Multi-Turn Interaction and Auxiliary Evaluations}
\label{app:simfid}

\subsection{Definitions of Reported Multi-Turn Metrics}
Table~\ref{tab:app_simfid_metrics} defines the five multi-turn interaction metrics retained in the main comparison and the appendix-only factor-anchor diagnostic. The main comparison averages 50 trajectories per model, whereas checkpoint-level analysis in Table~\ref{tab:app_checkpoint_results} uses a 30-case subset. Automatic metrics are first computed within a trajectory and then averaged over trajectories.

\begin{table}[!tbp]
\centering
\scriptsize
\setlength{\tabcolsep}{2.2pt}
\begin{tabular}{@{}P{0.25\columnwidth}cP{0.62\columnwidth}@{}}
\toprule
Metric & Dir. & Definition\\
\midrule
Responsiveness & $\uparrow$ & \emph{Judge:} Natural response to the counselor's questions, reflections, and clarifications rather than ignoring the latest turn or replying generically.\\
Specificity-continuity & $\uparrow$ & \emph{Judge:} Continuation of concrete personal topics and details without mechanically copying the initial history.\\
Non-repetition & $\uparrow$ & \emph{Judge:} Avoidance of fixed templates, repeated phrasing, and short-answer collapse across the trajectory.\\
Bigram overlap & $\downarrow$ & \emph{Automatic:} Mean, over client turns, of the maximum character-bigram set-overlap fraction with any other client turn in the same trajectory.\\
Factor-anchor distance (appendix only) & -- & \emph{Automatic:} Mean weighted stable-factor L2 from generated client turns to the held-out next response for the initial history. An anchor-retention diagnostic; valid state changes may increase it.\\
Adjacent-turn L2 & -- & \emph{Automatic:} Mean weighted stable-factor L2 between consecutive generated client turns. Measures change magnitude; lower values can reflect continuity or collapse.\\
\bottomrule
\end{tabular}
\caption{Definitions of the multi-turn interaction metrics and auxiliary factor-anchor diagnostic. Dashes indicate diagnostics without a universal quality direction.}
\label{tab:app_simfid_metrics}
\end{table}

For character-bigram overlap, let $G_i$ be the set of character bigrams in client turn $i$. The trajectory score is
\begin{equation}
\frac{1}{T}\sum_{i=1}^{T}\max_{j\neq i}\frac{|G_i\cap G_j|}{|G_i|},
\end{equation}
excluding empty bigram sets. Higher scores indicate more lexical repetition within a trajectory. The two factor-distance diagnostics measure anchor retention and adjacent-turn change magnitude, as defined in Table~\ref{tab:app_simfid_metrics}.

\subsection{Rollout Configuration}
The main interaction evaluation compares nine systems on the same 50 held-out cases from 33 source conversations. Cases are selected from a fixed randomized ordering. Each trajectory contains 15 counselor--client exchange pairs, yielding 450 transcripts and 6750 generated client turns. Checkpoint-level analysis uses the first 30 cases, shared by Base, 15 trained checkpoints, and three domain client-simulation baselines. This subset yields 570 transcripts and 8550 generated client turns. Qwen3.6-27B serves as both the fixed simulated counselor and the transcript judge, while the evaluated client simulator changes across conditions.

The trained simulators use temperature 0.7, top-$p$ 0.9, repetition penalty 1.05, and at most 512 new tokens. The domain baselines use temperature 0.7, top-$p$ 0.9, and at most 512 new tokens through the same Qwen2.5-7B-Instruct backbone. The counselor uses temperature 0.5, top-$p$ 0.9, and at most 512 tokens. Its system prompt follows an exploration--insight--action progression and requests open-ended questions, reflection, clarification, emotional validation, and gentle summaries. It prohibits diagnosis, prescriptions, treatment claims, medical/legal advice, and leaving the counselor role; severe-risk content triggers supportive referral language. Every simulator receives the same counselor prompt and initial case.

The transcript judge uses temperature 0 with thinking disabled and scores each complete 15-round trajectory on a 1--5 scale. It sees the observed next response only as a weak reference for the initial client state, with an explicit instruction that this response is not the unique correct continuation. It evaluates responsiveness, specificity-continuity, and non-repetition. Factor-distance and repetition diagnostics are computed automatically.

The main paper compares Base, SFT-E5, Emb-DPO-I5, SFA-I5, two I5 SFA ablations, and the domain baselines. SFT-E5 is the reported checkpoint after five epochs within a ten-epoch training run. Table~\ref{tab:app_checkpoint_results} reports all five evaluated stages of SFT, Emb-DPO, and SFA. Single-response stable-factor alignment is strongest at SFA-I5, whereas responsiveness, non-repetition, and character-bigram overlap reach their best values at SFA-I4.

On the 30 cases used for checkpoint analysis, SFA-I4 has higher responsiveness (3.533 vs. 3.400) and non-repetition (2.967 vs. 2.767) than SFA-I5. In the separate 1,180-example single-response evaluation, I5 has lower W-L2 (1.013 vs. 1.057). Interaction means in Table~\ref{tab:app_checkpoint_results} use 30 cases, compared with 50 in main Table~\ref{tab:main}.

\begin{table*}[!t]
\centering
\footnotesize
\setlength{\tabcolsep}{1.3pt}
\renewcommand{\arraystretch}{1.08}
\begin{tabular}{@{}l cc@{\hspace{5pt}}ccc@{\hspace{5pt}}cccccc@{}}
\toprule
& \multicolumn{2}{c}{Stable-Factor Align.} & \multicolumn{3}{c}{Text Similarity} & \multicolumn{6}{c}{Multi-Turn Interaction Evaluation}\\
\cmidrule(lr){2-3}\cmidrule(lr){4-6}\cmidrule(lr){7-12}
Model & W-L2 $\downarrow$ & MAE $\downarrow$ & Cos. $\uparrow$ & R-L $\uparrow$ & BS $\uparrow$ & Resp. $\uparrow$ & Spec. $\uparrow$ & Non-rep. $\uparrow$ & B-Ovl. $\downarrow$ & F-Dist & Adj-L2\\
\midrule
Base & 1.080 & 0.923 & 0.651 & 0.194 & 0.683 & 3.000 & 2.700 & 2.133 & 0.260 & 1.218 & 0.855\\
\addlinespace[1.5pt]
SFT-E1 & 1.113 & 0.954 & 0.636 & 0.204 & 0.674 & 1.800 & 2.067 & 1.300 & 0.477 & 1.191 & 0.938\\
SFT-E2 & 1.117 & 0.968 & 0.630 & 0.201 & 0.669 & 2.033 & 2.133 & 1.467 & 0.473 & 1.237 & 0.908\\
SFT-E3 & 1.103 & 0.956 & 0.634 & 0.205 & 0.673 & 2.067 & 2.267 & 1.667 & 0.384 & 1.240 & 1.069\\
SFT-E4 & 1.108 & 0.958 & 0.635 & \underline{0.209} & 0.672 & 2.000 & 2.267 & 1.500 & 0.377 & 1.206 & 0.985\\
SFT-E5 & 1.099 & 0.951 & 0.634 & 0.205 & 0.671 & 2.067 & 2.333 & 1.567 & 0.356 & 1.209 & 1.035\\
\addlinespace[1.5pt]
Emb-DPO-I1 & 1.045 & 0.893 & 0.668 & 0.190 & 0.690 & 2.833 & 2.600 & 1.600 & 0.273 & 1.252 & 0.810\\
Emb-DPO-I2 & 1.054 & 0.901 & 0.664 & 0.206 & 0.685 & 3.034 & 2.867 & 2.000 & 0.261 & 1.253 & 0.883\\
Emb-DPO-I3 & 1.043 & 0.893 & 0.671 & 0.189 & \underline{0.691} & 2.967 & 2.900 & 1.833 & 0.260 & 1.260 & 0.813\\
Emb-DPO-I4 & 1.038 & 0.889 & \underline{0.672} & \textbf{0.213} & 0.690 & 3.000 & 3.067 & 2.067 & 0.251 & 1.234 & 0.872\\
Emb-DPO-I5 & \underline{1.027} & \underline{0.878} & \textbf{0.676} & 0.200 & \textbf{0.692} & 3.267 & 2.933 & 2.133 & 0.256 & 1.213 & 0.842\\
\addlinespace[1.5pt]
SFA-I1 & 1.053 & 0.894 & 0.651 & 0.153 & 0.680 & 2.500 & 2.500 & 1.400 & 0.310 & 1.186 & 0.789\\
SFA-I2 & 1.045 & 0.905 & 0.653 & 0.200 & 0.683 & 3.200 & 2.967 & 2.400 & 0.224 & 1.168 & 0.831\\
SFA-I3 & 1.029 & 0.884 & 0.656 & 0.182 & 0.683 & 2.933 & 2.867 & 2.200 & 0.240 & 1.201 & 0.771\\
SFA-I4 & 1.057 & 0.917 & 0.648 & 0.201 & 0.678 & \textbf{3.533} & \underline{3.133} & \textbf{2.967} & \textbf{0.193} & 1.150 & 0.840\\
SFA-I5 & \textbf{1.013} & \textbf{0.868} & 0.655 & 0.194 & 0.685 & \underline{3.400} & \textbf{3.233} & \underline{2.767} & \underline{0.218} & 1.187 & 0.822\\
\addlinespace[1.5pt]
IA & 1.077 & 0.919 & 0.648 & 0.198 & 0.682 & 3.300 & 3.100 & 2.233 & 0.248 & 1.185 & 0.841\\
CCS & 1.090 & 0.946 & 0.636 & 0.174 & 0.674 & 3.167 & 3.033 & 2.533 & 0.229 & 1.230 & 0.842\\
PATIENT-$\psi$ & 1.083 & 0.933 & 0.648 & 0.197 & 0.682 & 3.133 & 3.100 & 2.367 & 0.224 & 1.264 & 0.874\\
\bottomrule
\end{tabular}
\caption{Checkpoint-level simulator-quality results. All single-response metrics use 1,180 held-out examples; 15-round interaction columns use the 30-case subset, whereas main Table~\ref{tab:main} uses 50 cases. E1--E5 denote SFT epochs; I1--I5 denote DPO iterations. Metrics and abbreviations follow the main table. F-Dist is the appendix-only factor-anchor diagnostic defined in Table~\ref{tab:app_simfid_metrics}. F-Dist and Adj-L2 are descriptive diagnostics without quality rankings. Bold/underline mark best/second-best distinct scores in directional columns at displayed precision; ties share marks.}
\label{tab:app_checkpoint_results}
\end{table*}

\subsection{General-Capability Evaluation}
\label{app:general_capability}
General capability is evaluated independently of the counseling test set. GSM8K uses all 1,319 test questions with zero-shot chain-of-thought generation and exact numeric-answer extraction. MMLU uses all 14,042 test questions, deterministic direct-answer prompting, and question-weighted accuracy as the primary statistic. We additionally report a macro-average that gives equal weight to each of its 57 subjects. Table~\ref{tab:app_general_capability} gives the complete checkpoint results.

\begin{table*}[!t]
\centering
\footnotesize
\setlength{\tabcolsep}{4.2pt}
\renewcommand{\arraystretch}{1.04}
\begin{tabular}{@{}lrrrrr@{}}
\toprule
& GSM8K & \multicolumn{2}{c}{MMLU Accuracy} & \multicolumn{2}{c}{MMLU Output Compliance}\\
\cmidrule(lr){2-2}\cmidrule(lr){3-4}\cmidrule(l){5-6}
Model & Accuracy (\%) & Micro (\%) & Subject macro (\%) & Exact format (\%) & Valid answer (\%)\\
\midrule
Base & 91.13 & 70.42 & 72.32 & 99.26 & 99.96\\
\addlinespace[1.5pt]
SFT-E1 & 90.60 & 70.62 & 72.44 & 99.34 & 99.94\\
SFT-E2 & 90.98 & 70.55 & 72.54 & 98.43 & 99.88\\
SFT-E3 & 90.60 & 70.54 & 72.54 & 97.54 & 99.84\\
SFT-E4 & 90.30 & 70.24 & 72.23 & 97.41 & 99.79\\
SFT-E5 & 90.14 & 70.14 & 72.19 & 97.39 & 99.74\\
\addlinespace[1.5pt]
Emb-DPO-I1 & 91.13 & 70.46 & 72.40 & 99.32 & 99.96\\
Emb-DPO-I2 & 90.45 & 70.54 & 72.45 & 99.45 & 99.97\\
Emb-DPO-I3 & 90.83 & 70.45 & 72.28 & 99.44 & 99.97\\
Emb-DPO-I4 & 90.90 & 70.43 & 72.25 & 99.64 & 99.97\\
Emb-DPO-I5 & 90.90 & 70.32 & 72.17 & 99.74 & 99.98\\
\addlinespace[1.5pt]
SFA-I1 & 90.83 & 70.34 & 72.28 & 99.42 & 99.96\\
SFA-I2 & 91.13 & 70.32 & 72.22 & 99.24 & 99.96\\
SFA-I3 & 90.75 & 70.37 & 72.28 & 99.39 & 99.96\\
SFA-I4 & 91.05 & 70.40 & 72.21 & 99.14 & 99.96\\
SFA-I5 & 90.90 & 70.31 & 72.13 & 99.55 & 99.96\\
\bottomrule
\end{tabular}
\caption{Complete general-capability and MMLU output-compliance results. Micro averages over all MMLU questions; subject macro first computes accuracy within each of the 57 subjects and then averages subjects equally. Exact format is the literal requested \texttt{ANSWER: [LETTER]} form. Valid answer is the fraction from which one A--D option can be parsed.}
\label{tab:app_general_capability}
\end{table*}

\begin{figure*}[!t]
\centering
\includegraphics[width=0.94\textwidth]{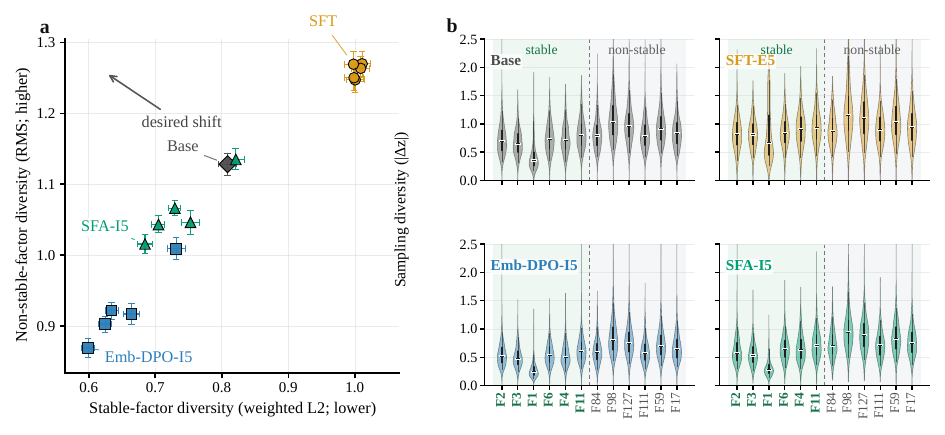}
\caption{Selective factor-space diversity under ten-sample held-out generation. Panel (a) maps checkpoint means and history-bootstrap 95\% confidence intervals: stable diversity is pairwise weighted L2 over six selected factors, and non-stable diversity is RMS over the other 122 factors. Panel (b) shows factor-level history distributions for representative checkpoints; violins include medians, IQRs, and 5th--95th percentile whiskers.}
\label{fig:selective_diversity}
\end{figure*}

Main-text Figure~\ref{fig:general_capability} shows every training stage relative to Base. On GSM8K, Base and SFA-I5 obtain 91.13\% and 90.90\%, a paired change of $-0.23$ percentage points (95\% confidence interval: $-1.21$ to $0.76$). On MMLU, their question-weighted accuracies are 70.42\% and 70.31\%, a change of $-0.11$ points ($-0.33$ to $0.11$).

Across SFA-I1--I5, GSM8K accuracy remains between 90.75\% and 91.13\%, while MMLU micro accuracy remains between 70.31\% and 70.40\%. All 15 paired bootstrap intervals on each benchmark include zero, as shown for every method in the main-text figure. The MMLU subject-macro result gives the same qualitative conclusion. SFT's point estimates decline at E4--E5 on both benchmarks, and its exact-format rate decreases steadily after E1. Its valid-answer rate remains high despite more unsolicited text around otherwise parseable answers, distinguishing formatting compliance from answer correctness.

For inferential analysis, each checkpoint is paired with Base at the question level. We use 200,000 paired bootstrap resamples for confidence intervals, two-sided exact McNemar tests for paired correctness, and Holm correction over the 15 comparisons within each benchmark. Every corrected comparison has $p_{\mathrm{Holm}}=1.000$. Among 224,672 MMLU outputs, 164 lack a valid parsed option and 171 reach the token limit. The paired tests detect no checkpoint-versus-Base difference after correction on either benchmark.

\subsection{Selective Factor-Space Diversity}
The ten-sample held-out output contains 1180 histories for each of 16 checkpoints, yielding 188800 generated responses. For each history and checkpoint, stable diversity is the mean pairwise weighted L2 over the six selected factors. Non-stable diversity is the mean pairwise root-mean-square distance over the remaining 122 factors, avoiding dimensionality-based scale inflation. The non-stable group is defined by exclusion under the historical-predictability criterion. Checkpoint means and bootstrap intervals use histories as the resampling unit.

For each displayed factor, reported quantiles use all 1180 history-level values, while violin densities use a subsample. Panel (b) includes six non-stable factors selected at random: F84, F98, F127, F111, F59, and F17.

Figure~\ref{fig:selective_diversity}(a) shows that SFT-E5 has high variation in both stable and non-stable factors. Emb-DPO-I5 has the lowest stable-factor diversity but also the lowest non-stable-factor diversity, suggesting broader contraction in the response-factor space. SFA-I5 has stable-factor diversity of 0.685 versus 0.998 for SFT-E5 and 0.599 for Emb-DPO-I5; its non-stable-factor diversity is 1.016 versus 0.869 for Emb-DPO-I5. This pattern is consistent with constraining variation in historically predictable factors without an equivalent contraction across the remaining factor space.

Figure~\ref{fig:selective_diversity}(b) shows individual-factor distributions for Base and the fifth checkpoint of each training method. SFT-E5 shows broad within-history diversity across both factor groups, Emb-DPO-I5 is more broadly contracted, and SFA-I5 has intermediate stable-factor diversity alongside broader non-stable-factor diversity than Emb-DPO-I5.

\subsection{Domain Client-Simulation Baselines}
\label{app:domain_baselines}
IA adapts the Interactive Agents client-role prompt: it supplies the visible profile, progressively discloses the presenting problem, requests natural client-only replies of one or two sentences, and forbids unsupported details or premature closure. CCS extracts a profile-grounded record of the presenting problem, change goal, persona, motivations, barriers, plans, and receptivity. A controller then chooses monotonic Precontemplation, Contemplation, or Preparation states and compatible actions (informing, hesitating, doubting, acknowledging, accepting, rejecting, or planning). State, action, and at most one profile fact constrain each one-to-three-sentence response without appearing in its text. Across all 750 turns, the controller maintains the intended monotonic state progression.

PATIENT-$\psi$ reconstructs CBT conceptualizations solely from the visible profile and prior turns. Each record contains life history, core/intermediate beliefs, coping strategies, three situation--thought--emotion--behavior entries, and an assigned conversational style. Its response prompt uses the most relevant entry, requests gradual client-only disclosure, and hides conceptualization labels. Neither the held-out next response nor PATIENT-$\psi$-CM is used. Each of the 50 cases uses three situations; assigned styles are verbose (40 cases), reserved (eight), and plain (two). Coping strategies are unspecified in two cases. All three baselines are adapted and evaluated on the present Chinese dataset with the common backbone and counselor.

Domain-baseline comparisons pair trajectories by initial case. We resample the 33 source conversations as clusters 10,000 times for percentile 95\% intervals, retaining all cases within each sampled cluster. Judge-score differences use SFA minus baseline; overlap and distance differences use baseline minus SFA. Positive distance differences denote smaller distances, interpreted as diagnostics using the definitions in Table~\ref{tab:app_simfid_metrics}. Intervals cover the five main-table metrics and appendix-only factor-anchor distance without multiple-comparison adjustment.

\subsection{Human Evaluation and Judge Calibration}
\label{app:human_evaluation}
Human raters evaluate the generated 15-round dialogue transcripts. From the main 50-case cohort, we randomly sampled ten source conversations and selected the first case in the fixed ordering for each. Selection was independent of model scores. Each case contributes one 15-round trajectory from Base, SFT, Emb-DPO, SFA, IA, CCS, and PATIENT-$\psi$ at their main-table checkpoints, giving 70 trajectories. The two SFA ablations are outside this human-evaluation subset.

The three raters were clinical counseling practitioners, each holding a master's degree in psychology and having at least four years of professional experience. Each evaluated all 70 trajectories using responsiveness, specificity-continuity, and non-repetition on the same 1--5 scale as the LLM judge. Each item includes the initial profile/history, the observed next response as a weak reference, and the complete generated dialogue. Raters score the client across the full trajectory rather than individual turns. Model identities are anonymized, and presentation order varies by rater. Instructions require independent scoring and clarify that supported hesitation, refusal, or brief replies do not automatically indicate poor quality. All 630 dimension-level human ratings are complete.

For each trajectory and dimension, human consensus is the unrounded arithmetic mean of the three ratings. Spearman $\rho$ compares these means with the corresponding LLM scores over all 70 trajectories, using average ranks for ties. Percentile 95\% intervals use 10,000 bootstrap resamples of the ten source conversations, retaining all seven systems within each sampled conversation. These intervals capture conversation-sampling variation with the three raters fixed.

\begin{table}[!tbp]
\centering
\small
\begin{tabular}{@{}lr@{}}
\toprule
Dimension & Spearman $\rho$\\
\midrule
Responsiveness & 0.650\\
Specificity-continuity & 0.516\\
Non-repetition & 0.570\\
\midrule
Equal-weight composite (auxiliary) & 0.650\\
\bottomrule
\end{tabular}
\caption{Human--LLM rank agreement over 70 trajectories. Human consensus is the unrounded mean of three raters. The auxiliary composite averages the three dimensions within each trajectory for both human consensus and the LLM judge.}
\label{tab:human_judge_agreement}
\end{table}

The conversation-cluster 95\% intervals are 0.485--0.773 for responsiveness, 0.364--0.639 for specificity-continuity, and 0.352--0.738 for non-repetition. As a supplementary summary, equal-weight three-dimension means within each of the 70 trajectories yield $\rho=0.650$ (0.490--0.766). The positive correlations indicate agreement with practitioners on relative trajectory rankings within the ten-conversation sample. The small sample and fixed raters limit how broadly this agreement can be generalized.

%% file: main.bbl
\begin{thebibliography}{38}
\providecommand{\natexlab}[1]{#1}

\bibitem[{Althoff et~al.(2016)Althoff, Clark, and
  Leskovec}]{althoff2016counseling}
Tim Althoff, Kevin Clark, and Jure Leskovec. 2016.
\newblock Large-scale analysis of counseling conversations: An application of
  natural language processing to mental health.
\newblock \emph{Transactions of the Association for Computational Linguistics},
  4:463--476.

\bibitem[{Amrhein et~al.(2003)Amrhein, Miller, Yahne, Palmer, and
  Fulcher}]{amrhein2003commitment}
Paul~C. Amrhein, William~R. Miller, Carolina~E. Yahne, Michael Palmer, and
  Laura Fulcher. 2003.
\newblock Client commitment language during motivational interviewing predicts
  drug use outcomes.
\newblock \emph{Journal of Consulting and Clinical Psychology}, 71(5):862--878.

\bibitem[{Arnaout et~al.(2026)}]{arnaout2026responsible}
Hiba Arnaout et~al. 2026.
\newblock \href {https://doi.org/10.18653/v1/2026.acl-long.347} {Responsible
  evaluation of {AI} for mental health}.
\newblock In \emph{Proceedings of the 64th Annual Meeting of the Association
  for Computational Linguistics (Volume 1: Long Papers)}, pages 7625--7660.

\bibitem[{Calvo and D'Mello(2010)}]{calvo2010affect}
Rafael~A. Calvo and Sidney D'Mello. 2010.
\newblock Affect detection: An interdisciplinary review of models, methods, and
  their applications.
\newblock \emph{IEEE Transactions on Affective Computing}, 1(1):18--37.

\bibitem[{Chen et~al.(2024)Chen, Xiao, Zhang, Luo, Lian, and Liu}]{chen2024m3}
Jianlyu Chen, Shitao Xiao, Peitian Zhang, Kun Luo, Defu Lian, and Zheng Liu.
  2024.
\newblock \href {https://doi.org/10.18653/v1/2024.findings-acl.137}
  {{M3-Embedding}: Multi-linguality, multi-functionality, multi-granularity
  text embeddings through self-knowledge distillation}.
\newblock In \emph{Findings of the Association for Computational Linguistics:
  ACL 2024}, pages 2318--2335.

\bibitem[{Cobbe et~al.(2021)Cobbe, Kosaraju, Bavarian, Chen, Jun, Kaiser,
  Plappert, Tworek, Hilton, Nakano, Hesse, and Schulman}]{cobbe2021gsm8k}
Karl Cobbe, Vineet Kosaraju, Mohammad Bavarian, Mark Chen, Heewoo Jun, Lukasz
  Kaiser, Matthias Plappert, Jerry Tworek, Jacob Hilton, Reiichiro Nakano,
  Christopher Hesse, and John Schulman. 2021.
\newblock \href {https://doi.org/10.48550/arXiv.2110.14168} {Training verifiers
  to solve math word problems}.
\newblock \emph{Preprint}, arXiv:2110.14168.

\bibitem[{Fabrigar et~al.(1999)Fabrigar, Wegener, MacCallum, and
  Strahan}]{fabrigar1999efa}
Leandre~R. Fabrigar, Duane~T. Wegener, Robert~C. MacCallum, and Erin~J.
  Strahan. 1999.
\newblock Evaluating the use of exploratory factor analysis in psychological
  research.
\newblock \emph{Psychological Methods}, 4(3):272--299.

\bibitem[{Fleeson(2001)}]{fleeson2001density}
William Fleeson. 2001.
\newblock Toward a structure- and process-integrated view of personality:
  Traits as density distributions of states.
\newblock \emph{Journal of Personality and Social Psychology},
  80(6):1011--1027.

\bibitem[{Fl{\"u}ckiger et~al.(2018)Fl{\"u}ckiger, Del~Re, Wampold, and
  Horvath}]{flueckiger2018alliance}
Christoph Fl{\"u}ckiger, A.~C. Del~Re, Bruce~E. Wampold, and Adam~O. Horvath.
  2018.
\newblock The alliance in adult psychotherapy: A meta-analytic synthesis.
\newblock \emph{Psychotherapy}, 55(4):316--340.

\bibitem[{Hendrycks et~al.(2021)Hendrycks, Burns, Basart, Zou, Mazeika, Song,
  and Steinhardt}]{hendrycks2021mmlu}
Dan Hendrycks, Collin Burns, Steven Basart, Andy Zou, Mantas Mazeika, Dawn
  Song, and Jacob Steinhardt. 2021.
\newblock \href {https://openreview.net/forum?id=d7KBjmI3GmQ} {Measuring
  massive multitask language understanding}.
\newblock In \emph{Proceedings of the International Conference on Learning
  Representations}.

\bibitem[{Hoang et~al.(2026{\natexlab{a}})Hoang, Mehri, Hsu, Sun, Truong, Doan,
  and Hakkani-T{\"u}r}]{hoang2026psibench}
Nguyen~Khoi Hoang, Shuhaib Mehri, Tse-An Hsu, Yi-Jyun Sun, Quynh Xuan~Nguyen
  Truong, Khoa~D Doan, and Dilek Hakkani-T{\"u}r. 2026{\natexlab{a}}.
\newblock \href {https://doi.org/10.18653/2026.multipsyche-1.10} {{PSI-Bench}:
  Interpretable and clinically meaningful evaluation of depression patient
  simulators}.
\newblock In \emph{Proceedings of the 1st Workshop on Multimodal, Multilingual,
  and Multicultural Mental Health and Psychotherapy (MultiPsyche)}, pages
  118--144. Association for Computational Linguistics.

\bibitem[{Hoang et~al.(2026{\natexlab{b}})Hoang, Rogers, and
  Ross}]{hoang2026standardised}
Van Hoang, Eoin Rogers, and Robert Ross. 2026{\natexlab{b}}.
\newblock \href {https://doi.org/10.18653/v1/2026.clpsych-1.21} {{LLM}s as
  standardised patients for motivational interviewing: How faithful are they?}
\newblock In \emph{Proceedings of the 11th Workshop on Computational
  Linguistics and Clinical Psychology (CLPsych 2026)}, pages 258--270.

\bibitem[{Hoerl and Kennard(1970)}]{hoerl1970ridge}
Arthur~E. Hoerl and Robert~W. Kennard. 1970.
\newblock Ridge regression: Biased estimation for nonorthogonal problems.
\newblock \emph{Technometrics}, 12(1):55--67.

\bibitem[{Horvath and Symonds(1991)}]{horvath1991alliance}
Adam~O. Horvath and B.~Dianne Symonds. 1991.
\newblock \href {https://doi.org/10.1037/0022-0167.38.2.139} {Relation between
  working alliance and outcome in psychotherapy: A meta-analysis}.
\newblock \emph{Journal of Counseling Psychology}, 38(2):139--149.

\bibitem[{Hu et~al.(2022)}]{hu2021lora}
Edward~J. Hu et~al. 2022.
\newblock {LoRA}: Low-rank adaptation of large language models.
\newblock In \emph{Proceedings of ICLR}.

\bibitem[{Huang et~al.(2026)Huang, Chbeir, Khatua, Wang, Tan, Ye, Bailey,
  Daniel, Louie, Koyejo, and Adeli}]{huang2026therapygym}
Fangrui Huang, Souhad Chbeir, Arpandeep Khatua, Sheng Wang, Sijun Tan, Kenan
  Ye, Lily Bailey, Merryn Daniel, Ryan Louie, Sanmi Koyejo, and Ehsan Adeli.
  2026.
\newblock \href {https://doi.org/10.48550/arXiv.2603.18008} {{TherapyGym}:
  Evaluating and aligning clinical fidelity and safety in therapy chatbots}.
\newblock \emph{Preprint}, arXiv:2603.18008.

\bibitem[{Keough(2026)}]{keough2026psychbench}
Patrick Keough. 2026.
\newblock \href {https://doi.org/10.48550/arXiv.2604.17359} {Plausible
  patients, impossible populations: Auditing epidemiological fidelity in large
  language model mental health simulations}.
\newblock \emph{Preprint}, arXiv:2604.17359.

\bibitem[{Kreyssig et~al.(2018)Kreyssig, Casanueva, Budzianowski, and
  Ga{\v{s}}i{\'c}}]{kreyssig2018neural}
Florian Kreyssig, I{\~n}igo Casanueva, Pawe{\l} Budzianowski, and Milica
  Ga{\v{s}}i{\'c}. 2018.
\newblock Neural user simulation for corpus-based policy optimisation of spoken
  dialogue systems.
\newblock In \emph{Proceedings of SIGDIAL}, pages 60--69.

\bibitem[{Li et~al.(2016)Li, Galley, Brockett, Gao, and
  Dolan}]{li2016diversity}
Jiwei Li, Michel Galley, Chris Brockett, Jianfeng Gao, and Bill Dolan. 2016.
\newblock A diversity-promoting objective function for neural conversation
  models.
\newblock In \emph{Proceedings of NAACL-HLT}, pages 110--119.

\bibitem[{Lin(2004)}]{lin2004rouge}
Chin-Yew Lin. 2004.
\newblock {ROUGE}: A package for automatic evaluation of summaries.
\newblock In \emph{Text Summarization Branches Out}, pages 74--81.

\bibitem[{Liu et~al.(2016)Liu, Lowe, Serban, Noseworthy, Charlin, and
  Pineau}]{liu2016evaluate}
Chia-Wei Liu, Ryan Lowe, Iulian Serban, Michael Noseworthy, Laurent Charlin,
  and Joelle Pineau. 2016.
\newblock How {NOT} to evaluate your dialogue system: An empirical study of
  unsupervised evaluation metrics for dialogue response generation.
\newblock In \emph{Proceedings of EMNLP}, pages 2122--2132.

\bibitem[{Liu et~al.(2025)Liu, Brie, Li, Biester, Lee, Pennebaker, and
  Mihalcea}]{liu2025eeyore}
Siyang Liu, Bianca Brie, Wenda Li, Laura Biester, Andrew Lee, James Pennebaker,
  and Rada Mihalcea. 2025.
\newblock \href {https://doi.org/10.18653/v1/2025.findings-acl.707} {{Eeyore}:
  Realistic depression simulation via expert-in-the-loop supervised and
  preference optimization}.
\newblock In \emph{Findings of the Association for Computational Linguistics:
  ACL 2025}, pages 13750--13770.

\bibitem[{Mergenthaler(1996)}]{mergenthaler1996emotion}
Erhard Mergenthaler. 1996.
\newblock Emotion--abstraction patterns in verbatim protocols: A new way of
  describing psychotherapeutic processes.
\newblock \emph{Journal of Consulting and Clinical Psychology},
  64(6):1306--1315.

\bibitem[{Mischel and Shoda(1995)}]{mischel1995caps}
Walter Mischel and Yuichi Shoda. 1995.
\newblock A cognitive-affective system theory of personality: Reconceptualizing
  situations, dispositions, dynamics, and invariance in personality structure.
\newblock \emph{Psychological Review}, 102(2):246--268.

\bibitem[{Picard(1997)}]{picard1997affective}
Rosalind~W. Picard. 1997.
\newblock \emph{Affective Computing}.
\newblock MIT Press, Cambridge, MA.

\bibitem[{Qiu and Lan(2026)}]{qiu2026interactive}
Huachuan Qiu and Zhenzhong Lan. 2026.
\newblock \href {https://doi.org/10.18653/v1/2026.starsem-conference.29}
  {Interactive agents: Simulating counselor--client psychological counseling
  via role-playing {LLM}-to-{LLM} interactions}.
\newblock In \emph{Proceedings of the 15th Joint Conference on Lexical and
  Computational Semantics (*{SEM} 2026)}, pages 410--427.

\bibitem[{{Qwen Team}(2024)}]{qwen2024qwen25}
{Qwen Team}. 2024.
\newblock \href {https://doi.org/10.48550/arXiv.2412.15115} {{Qwen2.5}
  technical report}.
\newblock \emph{Preprint}, arXiv:2412.15115.

\bibitem[{{Qwen Team}(2026)}]{qwen2026qwen36}
{Qwen Team}. 2026.
\newblock \href {https://qwen.ai/blog?id=qwen3.6-27b} {{Qwen3.6-27B}:
  Flagship-level coding in a {27B} dense model}.

\bibitem[{Rafailov et~al.(2023)Rafailov, Sharma, Mitchell, Manning, Ermon, and
  Finn}]{rafailov2023dpo}
Rafael Rafailov, Archit Sharma, Eric Mitchell, Christopher~D. Manning, Stefano
  Ermon, and Chelsea Finn. 2023.
\newblock Direct preference optimization: Your language model is secretly a
  reward model.
\newblock In \emph{Advances in Neural Information Processing Systems}.

\bibitem[{Schatzmann et~al.(2007)Schatzmann, Thomson, Weilhammer, Ye, and
  Young}]{schatzmann2007agenda}
Jost Schatzmann, Blaise Thomson, Karl Weilhammer, Hui Ye, and Steve Young.
  2007.
\newblock Agenda-based user simulation for bootstrapping a {POMDP} dialogue
  system.
\newblock In \emph{Human Language Technologies 2007: The Conference of the
  North American Chapter of the Association for Computational Linguistics;
  Companion Volume, Short Papers}, pages 149--152.

\bibitem[{Sharma et~al.(2020)Sharma, Miner, Atkins, and
  Althoff}]{sharma2020empathy}
Ashish Sharma, Adam Miner, David Atkins, and Tim Althoff. 2020.
\newblock A computational approach to understanding empathy expressed in
  text-based mental health support.
\newblock In \emph{Proceedings of EMNLP}, pages 5263--5276.

\bibitem[{Shi et~al.(2023)Shi, Sun, Zhang, Zhang, Ren, and Ren}]{shi2023rade}
Zhengliang Shi, Weiwei Sun, Shuo Zhang, Zhen Zhang, Pengjie Ren, and Zhaochun
  Ren. 2023.
\newblock \href {https://doi.org/10.18653/v1/2023.acl-long.719} {{RADE}:
  Reference-assisted dialogue evaluation for open-domain dialogue}.
\newblock In \emph{Proceedings of the 61st Annual Meeting of the Association
  for Computational Linguistics (Volume 1: Long Papers)}, pages 12856--12875.

\bibitem[{Shoda et~al.(1994)Shoda, Mischel, and
  Wright}]{shoda1994intraindividual}
Yuichi Shoda, Walter Mischel, and Jack~C. Wright. 1994.
\newblock Intraindividual stability in the organization and patterning of
  behavior: Incorporating psychological situations into the idiographic
  analysis of personality.
\newblock \emph{Journal of Personality and Social Psychology}, 67(4):674--687.

\bibitem[{Tausczik and Pennebaker(2010)}]{tausczik2010liwc}
Yla~R. Tausczik and James~W. Pennebaker. 2010.
\newblock The psychological meaning of words: {LIWC} and computerized text
  analysis methods.
\newblock \emph{Journal of Language and Social Psychology}, 29(1):24--54.

\bibitem[{Wang et~al.(2024)}]{wang2024patient}
Ruiyi Wang et~al. 2024.
\newblock {PATIENT-$\psi$}: Using large language models to simulate patients
  for training mental health professionals.
\newblock In \emph{Proceedings of EMNLP}, pages 12772--12797.

\bibitem[{Yang et~al.(2025)}]{yang2025consistent}
Yizhe Yang et~al. 2025.
\newblock Consistent client simulation for motivational interviewing-based
  counseling.
\newblock In \emph{Proceedings of ACL}, pages 20959--20998.

\bibitem[{Zhang et~al.(2020)Zhang, Kishore, Wu, Weinberger, and
  Artzi}]{zhang2020bertscore}
Tianyi Zhang, Varsha Kishore, Felix Wu, Kilian~Q. Weinberger, and Yoav Artzi.
  2020.
\newblock {BERTScore}: Evaluating text generation with {BERT}.
\newblock In \emph{Proceedings of ICLR}.

\bibitem[{Zhao et~al.(2017)Zhao, Zhao, and Eskenazi}]{zhao2017diversity}
Tiancheng Zhao, Ran Zhao, and Maxine Eskenazi. 2017.
\newblock Learning discourse-level diversity for neural dialog models using
  conditional variational autoencoders.
\newblock In \emph{Proceedings of ACL}, pages 654--664.

\end{thebibliography}
